\pdfoutput=1
\documentclass[11pt]{article}
\usepackage[preprint]{acl}
\usepackage{times}
\usepackage{latexsym}
\usepackage[T1]{fontenc}
\usepackage[utf8]{inputenc}
\usepackage{microtype}
\usepackage{inconsolata}
\usepackage{graphicx}
\usepackage{booktabs}
\usepackage{amsmath}
\usepackage{amssymb}
\usepackage{multirow}
\usepackage{xcolor}
\usepackage{enumitem}


\newcommand{\sys}{HandyMem}
\newcommand{\core}{HandyMem-core}
\newcommand{\ci}[2]{\,[{#1},\,{#2}]}

\title{\sys: A Live Conversational Memory System for Edge Devices}

\author{Jiayi Chen\textsuperscript{1}, Chuxu Zhang\textsuperscript{2}, Guiling Wang\textsuperscript{1} \\
  \textsuperscript{1}New Jersey Institute of Technology \quad \textsuperscript{2}University of Connecticut \\
  \texttt{jc2693@njit.edu} \quad \texttt{chuxu.zhang@uconn.edu} \quad \texttt{guiling.wang@njit.edu}}

\begin{document}
\maketitle

\begin{abstract}
AI assistants on phones should keep their memory of past conversations on the device, for privacy and offline use. Most memory systems write that memory with a language model as the conversation unfolds, and on a phone that writer shares one chip and one battery with the model that answers. We present \sys{}, an on-device memory with no LLM calls on its write path: it stores raw turns, resolves relative dates with rules, reranks retrieved turns with a cross-encoder, and answers with one call of a 1.7B reader. It runs end to end on an Android phone, an iPhone and a Raspberry Pi~5. It is far cheaper than memory written by a local LLM and, at a small reader with full evidence, not shown to be less accurate. A new turn is searchable moments after it arrives, even while the phone is answering, and storing a session costs a few joules, a fraction of what three published LLM writers cost on the same phone. On LoCoMo and a held-out benchmark, \sys{} outperforms at least nine of eleven local configurations of published systems, and still most even when they get its date resolver, a key component.
\end{abstract}

\section{Introduction}

\begin{figure}[t]
\centering
\includegraphics[width=\columnwidth]{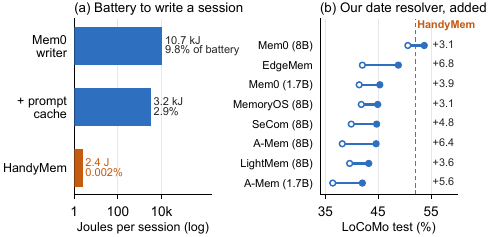}
\caption{(a) Battery energy to write one conversation session into memory on an Android phone. Top two bars: Mem0's recorded write calls, one per exchange, replayed through the phone's 1.7B model, without and with prompt caching. Bottom bar: \sys{}'s ingest, an estimate (one session of one conversation; \S\ref{sec:devices}, Appendix~\ref{app:write}). (b) LoCoMo test accuracy with a 1.7B reader for eight of the nine configurations of Table~\ref{tab:dates} that leave dates unresolved. Open circle: the system as released. Filled circle: with our rule-based date resolver added at read time. The number is the gain; each is significant (all but Mem0-8B's under a second judge). Dashed line: \sys{}'s accuracy.}
\label{fig:headline}
\end{figure}

\begin{figure*}[t]
\centering
\includegraphics[width=0.78\textwidth]{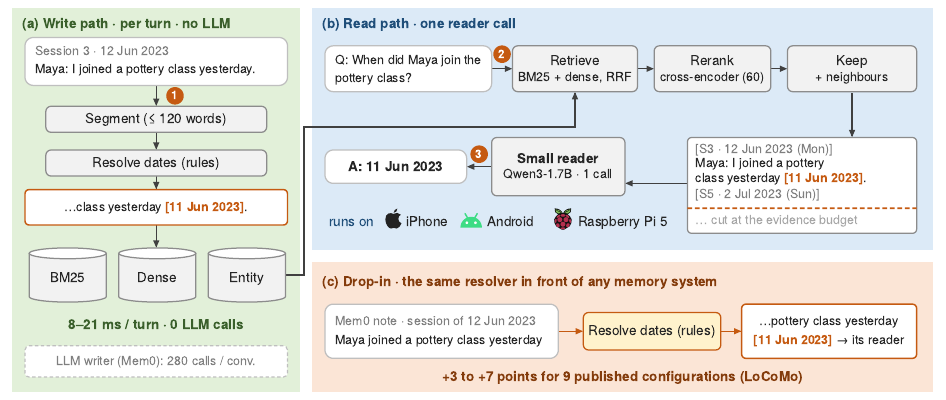}
\caption{\sys{} on a phone. (a) Writing. \textcircled{\scriptsize 1} Each turn is segmented, its relative dates are resolved by rules, and it is indexed, all without an LLM call. (b) Answering. \textcircled{\scriptsize 2} A question retrieves and reranks stored turns, and the evidence kept is laid out in time order with absolute dates; \textcircled{\scriptsize 3} the small reader answers in one call. (c) The date resolver needs only a stored item's text and its session date, so it also runs at read time in front of another system's memories (Table~\ref{tab:dates}). Accent colour marks what \sys{} adds. Illustrative example; logo credits: Appendix~\ref{app:repro}.}
\label{fig:overview}
\end{figure*}

A personal assistant that remembers past conversations is most useful on the device that holds them: private history stays local and the assistant works offline. But the device changes the cost model. The reader is a small model (1--4B parameters) that processes prompt tokens (\emph{prefill}) at 41--370 per second on the phones and the Pi we measure (Table~\ref{tab:devices}) and generates answer tokens more slowly still, and everything shares one battery.

Published memory systems were not built for this setting. Mem0 \citep{mem0}, A-Mem \citep{amem}, SeCom \citep{secom}, LightMem \citep{lightmem} and MemoryOS \citep{memoryos} use an LLM to extract, summarize or link memories as the conversation unfolds, with tens to thousands of writer calls per LoCoMo conversation (\S\ref{sec:sota}). On a phone the writer competes with the reader for one chip. Replayed on an Android phone's own 1.7B model, the write calls Mem0 makes for one conversation session take 9--35 minutes and up to a tenth of the battery (Figure~\ref{fig:headline}a), and a question asked meanwhile waits behind them (\S\ref{sec:devices}). We cost per-exchange writing because it is the write path of Mem0, the only published system here that matches raw turns on LoCoMo at a small reader. Writing once per session is cheap (SeCom: 0.2\% of the battery per session), but SeCom as released is 10--12 points behind \sys{}, and with our resolver and reranker it is only comparable to \sys{} (\S\ref{sec:sota}). Deferring the writer to idle time \citep{lightmem,sleeptime,gupta2026companion} leaves a backlog after every session, a freshness--latency trade-off that \citet{omri2026agentmemory} discuss for servers.

\sys{} takes the opposite position: \emph{at phone scale a per-exchange writer is not worth its cost}. Our design thesis is that a memory which stores raw turns, resolves their relative dates with rules and reranks what it retrieves with a small cross-encoder matches locally written memory at a small reader given full evidence. Such a memory is \emph{live}: a turn is searchable within about a second of being said, and no writer call stands between a question and its answer. \sys{} is built on this thesis (Figure~\ref{fig:overview}): its write path makes no LLM call and takes milliseconds per turn, and its read path answers in one call of the reader.

Each part is simple and known: LLM-free writing \citep{edgemem,zeromem}, raw history that rivals LLM-written memory at large readers \citep{longmemeval,letta2025,yuan2026diagnosing,bao2026naiverag,memorytax2026}, cross-encoder ranking of raw turns \citep{smartsearch2026,memfit} and rule-based date normalization \citep{heideltime,sutime,memfit}. What has been missing is the system that puts them on a phone, and evidence that this is enough there. We run \sys{} on an Android phone (CPU and GPU), an iPhone and a Raspberry Pi~5, compare it with seven published memory systems under pre-specified rules, and contribute:

\begin{itemize}
\item \textbf{A live memory system that runs on edge devices.} \sys{} writes raw turns in 8--21\,ms each with no LLM call and answers with one call of a small reader. It runs end to end on an Android phone, an iPhone and a Raspberry Pi~5; on LoCoMo the phones are as accurate as a laptop; on a held-out benchmark the iPhone and the Android GPU match the laptop and the Android CPU is 1.8 points behind (\S\ref{sec:devices}).
\item \textbf{Evidence that the minimal design is enough at a small reader.} On LoCoMo with a shared reader, \sys{} is more accurate than ten of eleven local configurations of seven published systems, as released, and than nine of the eleven once each is given our date resolver; Mem0 with an 8B writer is not shown to differ from it either way. On a held-out benchmark of real chats (REALTALK) it is more accurate than ten of the eleven as released (nine under a second judge); SimpleMem with an 8B writer is not separated from it there. Its minimal configuration (raw turns, resolved dates, a reranker) is comparable to the full system on LoCoMo and not separated from it on REALTALK, and we report where a writer still helps (\S\ref{sec:sota}, \S\ref{sec:analysis}).
\item \textbf{A drop-in date resolver.} Placed in front of published systems at read time, \sys{}'s rule-based resolver raises all nine configurations we tested on LoCoMo that leave relative dates unresolved, by 3--7 points (eight under a second judge). On the held-out benchmark it raises eight of nine such configurations under our main LLM judge and five under a second judge. Under the systems' own prompts the gain is established for two of four. Shared-prompt, small-reader comparisons that omit it are confounded by dates (\S\ref{sec:sota}).
\item \textbf{The on-device cost of the writer.} On an Android phone, \sys{} stores a session for an estimated 2.4\,J of processing energy. One session of Mem0's recorded write prompts, replayed through a 1.7B model on the same phone, draws 3.2--10.7\,kJ and, run beside the reader without preemption, halves the answers given in time. The 8B writer of Mem0's best accuracy row draws 9.3--39.5\,kJ for the same session. A writer called once per session is far cheaper, which bounds the claim: SeCom's draws 0.2\,kJ per session. On accuracy, notes from a 1.7B or 4B writer add 3--4 points only when merged with raw turns (\S\ref{sec:devices}, \S\ref{sec:analysis}).
\end{itemize}

\section{Related Work}

\paragraph{LLM-built conversational memory.} Mem0 extracts and updates facts per exchange \citep{mem0}; A-Mem \citep{amem} builds linked notes; SeCom \citep{secom} segments and compresses sessions; LightMem \citep{lightmem} filters and groups content before an offline update; MemoryOS \citep{memoryos} keeps short-, mid- and long-term stores; Zep, MemGPT, MemoryBank, HippoRAG and RAPTOR \citep{zep,memgpt,memorybank,hipporag,raptor} keep graph, paged, decaying or LLM-indexed stores. All call an LLM at write time, and most were evaluated with large readers (A-Mem also reports 1--3B readers) on benchmarks such as LoCoMo \citep{locomo} and LongMemEval \citep{longmemeval}. A controlled study found raw chunks match or beat LLM-extracted memory on LoCoMo, with retrieval mattering more than the write strategy \citep{yuan2026diagnosing}. SimpleMem \citep{simplemem2026} compares writer systems at Qwen3-1.7B without a raw-turn arm; we compare raw turns with six LLM-writer systems, SimpleMem among them, and EdgeMem at small on-device readers.

\paragraph{LLM-free and small-model memory.} EdgeMem \citep{edgemem} stores turns verbatim with a rule-built hypergraph and BM25 indexes; Zero-Mem \citep{zeromem} combines raw traces, an entity graph and a temporal hierarchy without LLM calls outside question answering; both were evaluated with large or remote readers. SmartSearch \citep{smartsearch2026} also ingests raw history without an LLM, with rule-based entity matching and score-adaptive truncation. MemFit \citep{memfit} stores turns verbatim (its one LLM call per segment writes a summary), reranks them with a cross-encoder, adds neighbouring turns and resolves relative dates by rule at read time, with 8B--27B and API readers on servers. MemLoRA \citep{memlora} distills memory adapters into 1.5--2B models trained on LoCoMo without measuring a device. MemFlow \citep{memflow2026} routes each question by intent to one of three memory tiers for a frozen Qwen3-1.7B, with LLM agents on the read path; it does not measure a device. We include EdgeMem, whose code is released, as a baseline.

\paragraph{Dates and deferred writing.} Rule-based date normalization is long established \citep{heideltime,sutime}; TReMu \citep{tremu} has an LLM infer event dates for temporal questions over multi-session dialogue, and Chronos \citep{chronos} keeps a calendar of events with resolved date ranges beside raw turns. Sleep-time compute \citep{sleeptime} and an edge companion \citep{gupta2026companion} defer work to idle time; RecMem \citep{recmem} keeps raw interactions retrievable and calls the writer only for recurring content, cutting construction tokens on servers; concurrent work builds memory from raw regions only when a query needs it \citep{yu2026buildonrecall}; \citet{omri2026agentmemory} characterize memory construction on servers, with its freshness--latency trade-offs and energy, spent whenever the writer runs. All still write with an LLM. \sys{} does not, and we measure that cost on phones.

\paragraph{On-device RAG and phone memory.} SmartRAG \citep{smartrag} runs graph RAG on OnePlus phones with Qwen3 readers; MobileRAG \citep{mobilerag} and EdgeRAG \citep{edgerag} manage vector indexes larger than memory; latency-aware RAG adapts configurations per query on servers \citep{sage,metis} or prompt length on phones \citep{elms}. None compares with conversational memory systems.

\section{\sys}
\label{sec:system}

\paragraph{Write path (no LLM).} A history of dated sessions grows turn by turn, and a question can arrive at any time. Each turn is split into units of up to 120 words. Relative dates are resolved against the session date by rules and written in the unit (``last Tuesday [2 May 2023]''; Appendix~\ref{app:write}). Units go into a BM25 index, a dense index (bge-small-en-v1.5, 384-d; \citealp{bge}) and an entity index of capitalized names and phrases. Nothing else is written: no summaries, no extracted facts, no LLM call.

\paragraph{Read path (one LLM call).} The question is analysed with rules (entities, temporal cues). BM25 and dense retrieval each propose 30 candidates, fused by reciprocal rank \citep{rrf}; up to 10 entity-matched units are added. A cross-encoder reranker (bge-reranker-base) scores up to 60 candidates. The kept set is every candidate within 10 logits of the best (at least 3, at most 25 units, or 40 for questions that ask for a count, list or summary, detected by rule) plus the turn preceding each of the top three. Evidence is laid out in session order under date headers (``[Session 5 $\cdot$ 3 July 2023 (Mon)]'') with resolved dates, cut in rank order to the evidence budget (2{,}300 tokens by default, \emph{full evidence}; the median LoCoMo prompt is 1{,}459 tokens), and read by the small model, Qwen3-1.7B, in one call with a generic prompt (Appendix~\ref{app:prompts}). For a question about the time between two events, a rule finds both events' resolved dates in the kept evidence and adds their difference as one line; it fires on 28 of the 400 LongMemEval-S test questions and on none of LoCoMo's test questions. All read-path constants were fixed on development data.

\paragraph{The minimal configuration.} \emph{\core{}} is \sys{} reduced to three parts: resolved dates, dense and sparse retrieval, and the reranker over whole turns, with wider candidate pools (100 per retriever, 200 reranked) and the evidence ordered by relevance and filled to the budget. We report it beside \sys{} throughout: where it matches the full system, these three parts carry the accuracy.

\paragraph{The resolver as a drop-in.} The date resolver needs only a stored item's text and its session date, so it also runs in front of another system's retrieved memories at read time, optionally with the reranker (\S\ref{sec:sota}). It is released as a standalone module.

\paragraph{Answering under a deadline.} When a question has a time limit, \sys{} gives the reader less evidence, sized to the device's reading and generation speed (Appendix~\ref{app:controller}). This is used only in \S\ref{sec:devices}'s timed experiments; we claim no accuracy gain.

\section{Experimental Setup}
\label{sec:setup}

\paragraph{Data.} Every parameter of the accuracy pipeline was set on development data (exceptions: Appendix~\ref{app:history}): 2{,}257 questions from LoCoMo, LongMemEval, LongBench, InfiniteBench and BEAM \citep{locomo,longmemeval,longbench,infinitebench,beam}. The primary test set is the LoCoMo test split, 940 questions over five conversations (the other five are development data). About a quarter of its questions are \emph{adversarial}: they ask about something the conversation never says, and the right answer is to say so. The held-out benchmark is REALTALK \citep{realtalk}: real chats collected over 21 days (10 conversations, 728 questions), unused before its test. LongMemEval-S (400 test questions; 130 for the writer baselines) is not held out (Appendix~\ref{app:history}).

\paragraph{Verdicts.} Protocols, margins and decision rules were written before each test run (self-attested; Appendix~\ref{app:history} lists every earlier use of the test data and the exceptions). For each baseline we report the difference \sys{} $-$ baseline with a 95\% confidence interval from a paired bootstrap over questions (10{,}000 resamples), and one of three verdicts. \sys{} is \emph{superior} when the whole interval is above 0, \emph{comparable} when the interval is above $-3$ points, and \emph{not separated} when the interval contains 0 but reaches below $-3$. Verdicts near a threshold are exploratory, and each baseline's memory was written once (Mem0-8B twice).

\paragraph{Readers and baselines.} The \emph{reader} is the model that answers from retrieved memory: Qwen3-1.7B or 4B \citep{qwen3}, greedy, with thinking off. A \emph{writer} is the model a baseline calls to build its memory. Each baseline runs its own released write path and retrieval method with a local Qwen3 writer (1.7B or 8B; Mem0 also 4B); we call each pairing of a system and a local writer a \emph{local configuration}, eleven in all. The systems were designed for API writers, so Mem0, A-Mem, SeCom and LightMem are also run with GPT-4o-mini. To compare memories and not prompts, every configuration's retrieved memories are answered by the same reader with the same prompt, the same 2{,}300-token evidence budget and the same reference date, the conversation's last session. Our changes to the baselines, such as one shared encoder (SeCom keeps its released encoder and, in Tables~\ref{tab:sota} and~\ref{tab:dates}, its retriever), are in Appendix~\ref{app:repro}. LightMem's default prompt quotes one test conversation, so it is scored on the other four. Three references share \sys{}'s code: \core{} (\S\ref{sec:system}; close to the Raw-RAG baseline of \citealp{bao2026naiverag} with resolved dates; our stand-in for MemFit, which we did not run), \emph{plain RAG} (\core{} without date resolution) and \emph{full context} (the most recent history that fits a 32K window).

\paragraph{Judging.} The LLM judge is DeepSeek's \texttt{deepseek-chat} at temperature 0, with one correctness prompt for all benchmarks (Appendix~\ref{app:prompts}). A second judge, GPT-4o-mini, checks the as-released, with-dates, held-out and device verdicts; we note each that changes. Two annotators, blind to system and judge, labelled 150 answers: the main judge agrees with them at Cohen's $\kappa=0.83$ and $0.87$, at least as well as they agree with each other ($0.75$), and the second judge at $0.70$ and $0.76$. The main judge is somewhat lenient, more towards Mem0 than \sys{} (Appendix~\ref{app:caveats}). Over 46{,}330 answers the two judges agree at $\kappa = 0.82$.

\paragraph{Devices.} We run \sys{} on four devices: a Mac M4 Pro laptop; a OnePlus Ace 6T Android phone (Snapdragon SM8845, 16\,GB), on 6 CPU threads or on its GPU; an iPhone 16 Pro Max (A18 Pro, 8\,GB); and a Raspberry Pi 5 (8\,GB, no GPU). The devices use llama.cpp with 8-bit weights for the reader and the reranker. Each device runs the whole system with no other computer; on the iPhone it is one app. Charge state was held fixed across compared latency runs, with the exceptions in Appendix~\ref{app:repro}.

\section{\sys{} on Devices}
\label{sec:devices}

\paragraph{Accuracy across devices.} Table~\ref{tab:devices} gives each device full evidence and no time limit. A device passes if its paired interval against the laptop includes 0; for the Pi and on REALTALK the gap must also be at most 1.5 points. On LoCoMo every device passes: the OnePlus CPU and GPU are within 0.53 points of the Mac, the iPhone is level with it ($0.00\ci{-0.85}{+0.85}$) and the Pi is 0.21 points below ($-0.21\ci{-1.60}{+1.17}$). The iPhone and the Pi are compared with Mac answers judged on the same day; for the iPhone this departs from our protocol (Appendix~\ref{app:write}). On REALTALK the iPhone gives the laptop's answers and the OnePlus GPU passes; the OnePlus CPU fails, $1.79\ci{0.14}{3.57}$ points behind (it passes under the second judge), and the Pi passes under the main judge only. On the OnePlus CPU, cutting evidence to meet 10\,s costs 3--9 test points.

\begin{table}[t]
\centering
\small
\setlength{\tabcolsep}{1.6pt}
\begin{tabular}{lrrrrrr}
\toprule
Device & Acc & p50 s & $\le$10\,s & tok/s & RAM & ms \\
\midrule
Mac M4 Pro & 52.45 & 1.3$^*$ & 100$^*$ & 2018 & -- & -- \\
OnePlus CPU & 52.55 & 16.0 & 6.0 & 94--155 & 5.0 & 13 \\
OnePlus GPU & 52.98 & 10.7 & 36.5 & 232 & -- & -- \\
iPhone 16 PM & 51.17$^\ddagger$ & 8.4 & 85.3 & 240--370 & 3.0 & 8 \\
Raspberry Pi 5 & 50.85$^\ddagger$ & 43.0 & 0.0 & 41 & 5.0 & 21 \\
\bottomrule
\end{tabular}
\caption{\sys{} on four devices (OnePlus: CPU and GPU) at full evidence, on the 940 LoCoMo test questions. Acc: judge accuracy (\%). p50\,s: median seconds per answer, retrieval included. $\le$10\,s: \% of answers within 10\,s. tok/s: the reader's prefill rate (after a long run and at its start). RAM: peak resident GB of reader, embedder and reranker (iPhone: whole app). ms: median ingest time per turn. $^*$Timed on 200 questions. $^\ddagger$In the same judging sessions the Mac scores 51.17 and 51.06. Run conditions: Appendix~\ref{app:write}.}
\label{tab:devices}
\end{table}

\paragraph{Writing costs joules.} Storing a turn takes a median of 13\,ms on the OnePlus, 21\,ms on the Pi and 8\,ms on an idle iPhone. On the OnePlus a session costs an estimated 2.4\,J of processing (Appendix~\ref{app:write}). Reading is where the time goes: of the 8.4--16\,s per answer, 1.6--3.5\,s is retrieval, mostly the reranker; a GPU answer costs 35\,J.

\paragraph{A per-exchange writer costs kilojoules.} We took the write calls Mem0 made for one LoCoMo conversation (568 turns, 30 sessions, 292 calls, the median conversation; recorded from its GPT-4o-mini run) and replayed them through each phone's own 1.7B model. On battery, the nine write calls of one session draw 10.7\,kJ net of idle draw, about 9.8\% of a full charge (3.2\,kJ and 2.9\% with llama.cpp's prompt cache): hundreds to thousands of times \sys{}'s ingest. Through the 8B writer of Mem0's most accurate local row (\S\ref{sec:sota}), the same nine calls take 2.2\,h and 39.5\,kJ, 35\% of the battery (0.5\,h and 9.3\,kJ, 8.3\%, with the cache).

\paragraph{A per-session writer is cheaper.} SeCom calls its writer once per session, not once per exchange. Replayed the same way, a session takes a median of 43\,s and 0.22\,kJ, 0.2\% of the battery: about 90 times \sys{}'s ingest, but 15--49 times less than Mem0's 1.7B writer; SimpleMem's windowed 8B writer costs about 2\,kJ (Appendix~\ref{app:write}). Our cost claim is about per-exchange writing.

\paragraph{Writing while answering.} We asked 199 development questions on each phone under three conditions: nothing else running; \sys{} ingesting a conversation, a turn every 2--3\,s; and Mem0's recorded write calls running on the same chip (Table~\ref{tab:live}). Each question has a deadline $\tau$, and the reader is given only as much evidence as it can read in that time (\S\ref{sec:system}). \sys{}'s own writing does no detectable harm to latency, answers in time or accuracy, though on the iPhone a turn then takes 1\,s to store. The per-exchange writer, run without preemption, does: on the OnePlus it competes for the reader's cores, so the reader's prefill rate falls by two thirds, answers in time fall from 84 to 39\% ($-45.2\ci{-53.3}{-36.7}$), and accuracy falls by 19 points because the evidence must be cut further. On the iPhone, where the writer shares the reader's slot, questions wait behind write calls of about 46\,s (median answer 50\,s; we ran that condition for 10 questions only). On the OnePlus, pausing the writer whenever a question arrived was inconclusive: it failed our pre-set rule (87.9\% in time against 94.5\% on an idle phone), but by no more than the drift between runs, and the writer finished only 50 calls in 96 minutes (Appendix~\ref{app:write}).

\paragraph{One live index, one deadline.} Table~\ref{tab:live}'s runs write to one index and read from another. In two further pre-specified tests on the OnePlus, 1{,}046 questions read the index while a turn is written to it every 2\,s: a new turn is searchable 0.11\,s after it arrives, and accuracy on these fresh facts is 53.3 against 52.6 for a control that writes nothing. And at $\tau=10$\,s, with Mem0's writing time not counted, \sys{} and Mem0's 8B-written memories are comparable in answers both correct and in time (40.2\% against 37.9\%). When time is ignored Mem0's memories are more accurate, by 4.7 points under the main judge and, with our dates, by 6.4 under both judges (Appendix~\ref{app:write}).

\begin{table}[t]
\centering
\small
\setlength{\tabcolsep}{5pt}
\begin{tabular}{lrrrr}
\toprule
Concurrent writing & Acc & In time & Goodput & p50 s \\
\midrule
\multicolumn{5}{l}{\emph{OnePlus CPU ($\tau=10$\,s)}} \\
none & 49.7 & 83.9 & 41.2 & 7.2 \\
\sys{} ingest & 50.8 & 95.5 & 50.3 & 7.0 \\
Mem0 writer & 30.7 & 38.7 & 12.6 & 10.8 \\
\midrule
\multicolumn{5}{l}{\emph{iPhone ($\tau=5$\,s)}} \\
none & 56.3 & 95.5 & 54.8 & 3.6 \\
\sys{} ingest & 54.8 & 95.0 & 52.8 & 3.5 \\
Mem0 writer$^\dagger$ & -- & 0.0 & 0.0 & 50 \\
\bottomrule
\end{tabular}
\caption{Answering questions while memory is being written (199 LoCoMo development questions per row). Concurrent writing: none, \sys{}'s own ingest, or Mem0's recorded write calls replayed on the phone's 1.7B model without preemption. Rows ran in sequence; an idle phone answers 84--94\% in time across sessions. In time: \% answered within the deadline $\tau$. Goodput: \% answered correctly within $\tau$. Each phone's deadline is set to its own speed. To meet $\tau$ the runtime skips the reranker on 58\%, 58\% and 99.5\% of OnePlus questions in the three rows (Appendix~\ref{app:write}). $^\dagger$On 10 questions, 9 scored.}
\label{tab:live}
\end{table}

\section{Comparison with Published Memory Systems}
\label{sec:sota}

\begin{table*}[t]
\centering
\scriptsize
\setlength{\tabcolsep}{2.5pt}
\resizebox{\textwidth}{!}{\begin{tabular}{lrrlrlrrr}
\toprule
 & \multicolumn{3}{c}{As released} & \multicolumn{2}{c}{With our date resolver} & Write & \multicolumn{2}{c}{Measured s / answer} \\
\cmidrule(lr){2-4}\cmidrule(lr){5-6}\cmidrule(lr){8-9}
System (writer) & Acc & Non-Adv & $\Delta$ \sys{} $-$ system [95\% CI] & Acc & $\Delta$ \sys{} $-$ system [95\% CI] & calls & OnePlus & Mac \\
\midrule
\sys{} & \textbf{52.02} & \textbf{65.2} & -- & -- & -- & \textbf{0} & \textbf{21.0} & 1.30 \\
\midrule
Mem0 (1.7B) & 41.38 & 50.2 & $+10.64\ci{+7.34}{+13.83}$ superior & 45.32 & $+6.70\ci{+3.62}{+9.68}$ superior & 280 & -- & 1.60 \\
Mem0 (4B) & 45.64 & 55.9 & $+6.38\ci{+2.98}{+9.68}$ superior & 49.79 & $+2.23\ci{-0.96}{+5.43}$ comparable & 280 & -- & -- \\
Mem0 (8B) & 50.64 & 62.3 & $+1.38\ci{-1.81}{+4.57}$ comparable & 53.72 & $-1.70\ci{-4.57}{+1.17}$ not separated & 280 & 43.6 & 1.62 \\
Mem0 (GPT-4o-mini)$^\P$ & 53.51 & 66.5 & $-1.49\ci{-4.57}{+1.70}$ reference & 56.60 & $-4.57\ci{-7.45}{-1.60}$ reference & 280 & -- & -- \\
A-Mem (1.7B) & 36.38 & 41.2 & $+15.64\ci{+12.34}{+18.94}$ superior & 42.02 & $+10.00\ci{+6.91}{+13.19}$ superior & 2{,}176 & -- & 1.52 \\
A-Mem (8B) & 38.19 & 42.7 & $+13.83\ci{+10.32}{+17.23}$ superior & 44.57 & $+7.45\ci{+4.26}{+10.64}$ superior & 1{,}649 & -- & 1.35 \\
SeCom (8B) & 39.89 & 47.4 & $+12.13\ci{+8.83}{+15.43}$ superior & 44.68 & $+7.34\ci{+4.26}{+10.43}$ superior & 26 & 38.8$^\circ$ & 1.49$^\circ$ \\
LightMem (8B)$^\ddagger$ & 39.68 & 46.6 & $+13.04\ci{+9.17}{+16.91}$ superior & 43.41 & $+9.31\ci{+5.59}{+13.18}$ superior & 50 & -- & \textbf{1.20} \\
MemoryOS (8B) & 41.81 & 47.6 & $+10.21\ci{+6.70}{+13.72}$ superior & 44.89 & $+7.13\ci{+3.83}{+10.53}$ superior & 1{,}034 & -- & 1.42 \\
SimpleMem (1.7B)$^\star$ & 25.32 & 15.9 & $+26.70\ci{+22.23}{+31.06}$ superior & 25.32 & $+26.70\ci{+22.34}{+31.06}$ superior & 35 & -- & -- \\
\quad released temperatures$^\star$ & 27.34 & 21.6 & $+24.68\ci{+20.43}{+28.94}$ superior & 27.77 & $+24.26\ci{+20.00}{+28.51}$ superior & 34 & -- & -- \\
SimpleMem (8B)$^\star$ & 41.60 & 49.4 & $+10.43\ci{+6.91}{+13.83}$ superior & 42.34 & $+9.68\ci{+6.17}{+12.98}$ superior & 17 & -- & -- \\
EdgeMem 0.1.3 & 42.02 & 51.9 & $+10.00\ci{+6.81}{+13.09}$ superior & 48.83 & $+3.19\ci{+0.43}{+5.85}$ superior & 0 & 42.1 & 1.55 \\
\midrule
\textit{\core{}} & 52.13 & 65.0 & $-0.11\ci{-2.55}{+2.34}$ & -- & -- & 0 & 37.6 & 1.41 \\
\textit{Plain RAG} & 45.53 & 55.2 & $+6.49\ci{+3.51}{+9.36}$ & 52.45 & $-0.43\ci{-2.98}{+2.13}$ & 0 & -- & 1.40 \\
\bottomrule
\end{tabular}}
\caption{Published memory systems against \sys{} under one reader, one prompt and the same reference date (LoCoMo test, 940 questions, adversarial questions included; Qwen3-1.7B reader in llama.cpp on a laptop; 2{,}300 evidence tokens; main judge). \emph{As released}: the system unchanged. \emph{With our date resolver}: the same evidence with its relative dates resolved at read time. Non-Adv: accuracy on the 719 questions that are not adversarial. $\Delta$: \sys{} minus the system, with a paired-bootstrap interval; \emph{superior}: its lower bound is above 0; \emph{comparable}: above $-3$; otherwise \emph{not separated}. Bold: best local value outside the italic rows. Write calls: LLM calls to build one conversation's memory. Measured s/answer: median seconds per answer with each system's prompt replayed on the device; baselines are charged only for question embedding and search (details in Appendix~\ref{app:tables}). Italic: built from \sys{}'s code. $^\P$Mem0 with the API writer it was designed for, a reference without a verdict. $^\ddagger$On the four conversations LightMem's prompt does not quote. $^\star$SimpleMem resolves dates itself and makes 6.6--7.0 further LLM calls per question at retrieval. $^\circ$With the bge-small search of Appendix~\ref{app:tables}. The pre-registered comparison, with the same verdicts, is in Table~\ref{tab:sotareg}.}
\label{tab:sota}
\end{table*}

\paragraph{Accuracy at a small reader.} Table~\ref{tab:sota} compares \sys{} with seven published systems in eleven local configurations, all answered by the same 1.7B reader. As released, \sys{} is superior to ten of the eleven under both judges, by 6--16 points (25--28 for SimpleMem with a 1.7B writer, most of whose extraction calls fail). The exception is Mem0 with an 8B writer, to which \sys{} is comparable ($+1.38\ci{-1.81}{+4.57}$). Mem0 with its GPT-4o-mini API writer, a reference, does not differ detectably. The adversarial quarter of LoCoMo hides part of the gap, because most systems score 10--24\% on those questions (SimpleMem-1.7B, which often retrieves nothing, 56\%): without them the leads grow (Table~\ref{tab:sota}, Non-Adv; Appendix~\ref{app:write}). The superior verdicts survive resampling whole conversations, giving each baseline the best of four evidence budgets, and answering with Mem0's own prompt (Appendix~\ref{app:write}). A second Mem0-8B write with the same configuration is not separated from \sys{}, and with the 4B reader Mem0-8B is ahead (\S\ref{sec:analysis}; Appendix~\ref{app:tables}).

\begin{table}[t]
\centering
\small
\setlength{\tabcolsep}{3pt}
\begin{tabular}{lrr}
\toprule
System (writer) & S $\rightarrow$ + dates & Gain [95\% CI] \\
\midrule
Mem0 (8B) & 50.6 $\rightarrow$ 53.7 & $+3.1\ci{+1.3}{+4.9}$ \\
Mem0 (1.7B) & 41.4 $\rightarrow$ 45.3 & $+3.9\ci{+2.1}{+5.7}$ \\
Mem0 (4B) & 45.6 $\rightarrow$ 49.8 & $+4.2\ci{+2.2}{+6.1}$ \\
A-Mem (8B) & 38.2 $\rightarrow$ 44.6 & $+6.4\ci{+4.5}{+8.3}$ \\
A-Mem (1.7B) & 36.4 $\rightarrow$ 42.0 & $+5.6\ci{+3.8}{+7.4}$ \\
SeCom (8B) & 39.9 $\rightarrow$ 44.7 & $+4.8\ci{+2.9}{+6.7}$ \\
LightMem (8B) & 39.6 $\rightarrow$ 43.2 & $+3.6\ci{+2.0}{+5.2}$ \\
MemoryOS (8B) & 41.8 $\rightarrow$ 44.9 & $+3.1\ci{+1.4}{+4.8}$ \\
EdgeMem (none) & 42.0 $\rightarrow$ 48.8 & $+6.8\ci{+4.6}{+9.0}$ \\
SimpleMem (8B) & 41.6 $\rightarrow$ 42.3 & $+0.7\ci{-0.2}{+1.8}$ \\
SimpleMem (1.7B) & 25.3 $\rightarrow$ 25.3 & $+0.0\ci{-0.7}{+0.7}$ \\
\midrule
\textit{Plain RAG} & 45.5 $\rightarrow$ 52.4 & $+6.9\ci{+4.7}{+9.0}$ \\
\bottomrule
\end{tabular}
\caption{What \sys{}'s date resolver adds to other systems. S: the published system as released. + dates: the same system after the rule-based resolver rewrites the relative dates in its retrieved memories at read time; nothing else in the prompt changes. LoCoMo test, 940 questions, 1.7B reader without reasoning tokens, main judge; LightMem is scored on all 940 here. SimpleMem resolves dates itself, so it is the control. Held-out: Table~\ref{tab:realtalk}.}
\label{tab:dates}
\end{table}

\paragraph{The resolver as a drop-in.} Part of the gap above is dates: \sys{} resolves relative dates, and six of the seven published systems leave them unresolved in their stored memories (SimpleMem resolves them when writing, \citealp{simplemem2026}; the answer prompts of Mem0 and EdgeMem ask the reader to). We passed every memory line of each system's recorded prompt through our resolver at read time, using the date of the line's session header as the reference, and changed nothing else (Tables~\ref{tab:sota} and~\ref{tab:dates}; Figure~\ref{fig:headline}b). In blind checks its inserted dates are correct in 149 of 150 samples from the held-out benchmark and wrong in none, and it resolves every relative date in 116 of 120 sampled turns (Appendix~\ref{app:caveats}). The nine configurations that leave dates unresolved gain 3.1--6.8 points, each significantly (all but Mem0-8B under the second judge); on temporal questions Mem0-8B and SeCom gain 19 and 29 points. SimpleMem, the control, gains nothing. Under four systems' own answer prompts (pre-registered), temporal questions still rise by 8--41 points, but the overall gain is established only for A-Mem-8B ($+3.2\ci{+1.6}{+4.8}$) and EdgeMem ($+6.5\ci{+4.6}{+8.5}$), not for Mem0-8B ($+0.7\ci{-2.0}{+3.5}$) or LightMem-8B ($+1.5\ci{+0.0}{+2.9}$), so the confound is established only under the shared prompt (Appendix~\ref{app:caveats}).

With dates added, \sys{} stays superior to nine of the eleven configurations (by 3.2--10.0 points; 24--27 for SimpleMem-1.7B) and is comparable to Mem0 with a 4B writer ($+2.2\ci{-1.0}{+5.4}$). The remaining configuration is Mem0-8B, which with dates scores 1.7 points above \sys{} ($-1.7\ci{-4.6}{+1.2}$). By our rule the two are not separated, and we claim no accuracy advantage over Mem0 with an 8B writer. What separates them is cost: 280 writer calls per conversation. The most accurate configuration we ran pairs an API writer with our resolver: Mem0 with GPT-4o-mini and dates scores 56.6, above \sys{} ($-4.6\ci{-7.5}{-1.6}$; $-2.5\ci{-5.4}{+0.5}$ under the second judge). We also added \sys{}'s reranker over each system's own candidates; it helps only SeCom's segments under bge-small search ($+9.0$, to 51.9, comparable to \sys{}; Table~\ref{tab:module}).

\paragraph{A held-out benchmark.} After every design choice was fixed, we ran pre-specified tests on REALTALK (\S\ref{sec:setup}). We report a controlled replay (one reference date for every system, the resolver applied to exactly the memories kept without it; Appendix~\ref{app:caveats}), which covers all eleven configurations (Table~\ref{tab:realtalk}). As released, \sys{} is superior to ten of the eleven, by 4--24 points; its lead over Mem0-8B ($+4.4$) is not established under the second judge. The exception is SimpleMem with an 8B writer: 47.5 against \sys{}'s 46.6 ($-1.0\ci{-5.0}{+3.0}$, not separated; it is 10 points behind on LoCoMo). With dates added, \sys{} is superior to seven, comparable to EdgeMem and Mem0-4B, and not separated from Mem0-8B ($-0.1$) and SimpleMem-8B ($-1.2$). The resolver raises eight of the nine configurations that leave dates unresolved, by 2.5--5.6 points, and five of them under the second judge; \core{} is again not separated from \sys{} ($-0.8\ci{-4.5}{+2.9}$; ahead under the second judge, Appendix~\ref{app:caveats}). On held-out data too, no writer configuration is shown to beat raw turns with resolved dates. On LongMemEval-S (not held out) \sys{} is comparable to Mem0-8B and superior to SeCom-8B (Appendix~\ref{app:tables}).

\begin{figure}[t]
\centering
\includegraphics[width=0.76\columnwidth]{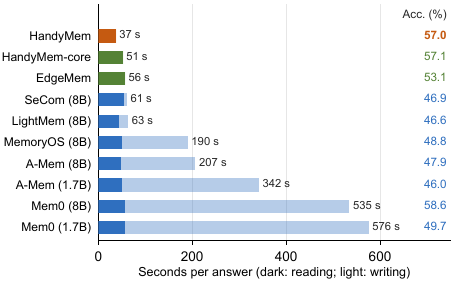}
\caption{Cost against accuracy on the OnePlus CPU, for each system with our dates and up to 100 reasoning tokens. Bars: seconds of phone computation per answer, modelled from measured rates (Appendix~\ref{app:tables}; dark: reading and answering; light: writing memory, shared over a conversation's 188 questions). Right: LoCoMo test accuracy. Orange: \sys{}; green: other systems without an LLM writer; blue: LLM-writer systems.}
\label{fig:frontiermain}
\end{figure}

\paragraph{With reasoning tokens.} When the reader may reason for up to 100 tokens before answering, every system gains 2.6--5.0 points and the verdicts above stand (Table~\ref{tab:reasoning}; Appendix~\ref{app:caveats}). Every writer system in Figure~\ref{fig:frontiermain} is then less accurate and slower than \sys{} except Mem0-8B with our dates: 58.6 against 57.0, at 4.8--14.6 times the modelled device time (Appendix~\ref{app:tables}).

\section{Ablation and Analysis}
\label{sec:analysis}

\begin{table}[t]
\centering
\small
\setlength{\tabcolsep}{3pt}
\begin{tabular}{lrlr}
\toprule
Component removed & Acc & $\Delta$ [95\% CI] & LoCoMo \\
\midrule
None (\sys{}) & 47.7 & -- & -- \\
Date resolution$^\star$ & 44.2 & $-3.5\ci{-4.9}{-2.1}$ & $-10.2$ \\
Reranker & 44.4 & $-3.3\ci{-5.0}{-1.6}$ & $-8.3$ \\
Chronological layout & 46.0 & $-1.7\ci{-3.3}{-0.1}$ & $-2.4$ \\
Segmentation & 46.7 & $-0.9\ci{-2.3}{+0.5}$ & $-0.5$ \\
Entity index & 46.9 & $-0.8\ci{-1.8}{+0.2}$ & $-2.1$ \\
Event-date calculator & 47.6 & $-0.0\ci{-0.6}{+0.5}$ & $-0.2$ \\
\bottomrule
\end{tabular}
\caption{Ablation: accuracy when one component of \sys{} is removed (2{,}257 development questions, 1.7B reader). $\Delta$: change from the full system. LoCoMo: the same on the 821 non-adversarial LoCoMo development questions. $^\star$Also hides session dates.}
\label{tab:ablation}
\end{table}

\paragraph{Ablation: two parts carry the accuracy.} With one component removed at a time on development data (Table~\ref{tab:ablation}), date resolution and the reranker carry most of the accuracy and chronological layout is third; the other three are not significant.

\paragraph{The minimal configuration is enough.} On LoCoMo test, \core{} is comparable to \sys{} at the 1.7B ($-0.11\ci{-2.55}{+2.34}$) and 4B ($-0.21\ci{-2.87}{+2.45}$) readers, and is not separated from it on REALTALK. So the accuracy needs only raw turns, resolved dates and a reranker. The other parts shorten the default prompt (Appendix~\ref{app:tables}) and add 10.5 points on LongMemEval-S (1.7B reader). We claim no gain from them on LoCoMo or REALTALK: our thesis describes \core{}; the rest helps on LongMemEval-S's longer histories.

\paragraph{Where a writer still helps.} Mem0-8B is better on knowledge-update questions and 2.45 points ahead with the 4B reader at the pre-set evidence budget, and Mem0 with an API writer and our resolver is 4.6 points ahead (\S\ref{sec:sota}). A phone-sized writer also adds to raw turns: in a pre-registered LoCoMo test, Mem0's notes from a 4B or 1.7B writer, merged with \core{}'s raw turns at equal budget, add 3.7 and 3.4 points, but alone score 2.0 and 4.8 below raw turns (Appendix~\ref{app:caveats}). Such notes supplement raw turns, as in RecMem \citep{recmem}, but need every session written (\S\ref{sec:devices}). At 10$\times$ the history (LongMemEval-M) \sys{} loses 5.8 points (Appendix~\ref{app:tables}): our claim is for small readers and LoCoMo-sized histories.

\section{Conclusion}

\sys{} is a conversational memory that writes without an LLM and runs on an Android phone, an iPhone and a Raspberry Pi~5. It makes a new turn searchable moments after it arrives, at a fraction of a per-exchange LLM writer's battery cost. At a 1.7B reader it outperforms ten of eleven local configurations of published systems on LoCoMo and at least nine on a held-out benchmark, all except Mem0 and SimpleMem with 8B writers, and still most of them once they are given its date resolver. Under a shared prompt that resolver adds 3--7 points on LoCoMo to systems without one.

\section*{Limitations}

\textbf{Accuracy.} \sys{}'s own minimal configuration is comparable to it on LoCoMo, and \sys{} is not separated from Mem0 with an 8B writer: on the held-out benchmark with dates the difference is $-0.1\ci{-4.0}{+3.7}$, so non-inferiority at our 3-point margin is unresolved, and at the 4B reader Mem0-8B is ahead. On the held-out benchmark SimpleMem with an 8B writer is not separated from \sys{} either, and the resolver's gain is not established under Mem0's or LightMem's own answer prompt. The primary test set has five conversations; LongMemEval-S's test questions had been answered by an earlier version of the system; the held-out benchmark was scored twice (the second time as a controlled replay). Each baseline was written once (Mem0-8B twice) and replayed through a shared reader and prompt, which discourages abstention. Accuracy is judge-based, with human labels from two annotators on samples, and the date rules are English-only. The main judge is not deterministic: in one session it gave 13 of 728 identical answer pairs different verdicts, so a device verdict from one judging pass within about half a point of our 1.5-point limit is undetermined (the Android CPU's REALTALK gap held over six passes). \textbf{Devices.} We measured two phones with 8 and 16\,GB of memory and a Raspberry Pi, with LoCoMo questions except for one REALTALK run per setting: there the iPhone and the Android phone's GPU matched the laptop, the Android phone's CPU scored 1.8 points below it, and the Pi scored 1.0 below it, which meets our rule under the main judge but not under the second; the iPhone's LoCoMo claim rests on a same-day check added after its pre-set rule had failed, and the REALTALK runs after the first were specified once the Android CPU result was known; the Android phone ran inside Termux, and the iPhone ran the whole system only for Table~\ref{tab:devices}, its rows of Table~\ref{tab:live} and its REALTALK run: in its other deadline runs and its write replay, index lookups and other non-model code ran on a laptop over Wi-Fi. Peak memory (3.0--5.0\,GB in Table~\ref{tab:devices}; up to 3.6\,GB on the iPhone in other runs) exceeds the app limit of smaller phones; 4-bit (Q4) reader weights lower the reader's peak from 4.5 to 3.0\,GB on the phone but narrowly miss our accuracy margin ($-1.1\ci{-3.1}{+0.9}$). The on-phone cost of an LLM writer is a replay of one session of a per-exchange writer's recorded calls, not a run of each system's SDK; writing while the phone charges is not costed, and SimpleMem's windowed writer is costed from one completed write window and five questions of one conversation, with calls re-recorded from 4-bit weights (Appendix~\ref{app:write}). Under a 10\,s deadline \sys{} is comparable to Mem0-8B's memories, not better, and behind them when time is ignored. The single-index live test ran on one phone with development conversations, and its sample was enlarged after a first inconclusive 200 questions. \textbf{Protocol.} An earlier version of this system used the test splits, and the authors had seen its results (Appendix~\ref{app:history}); baselines use released defaults with the changes in Appendix~\ref{app:repro} and were not tuned. Appendix~\ref{app:caveats} lists further caveats by experiment.

\section*{Ethics Statement}

\sys{} is designed to keep personal conversation history on the user's device. The benchmarks are public and contain synthetic or consented conversations; we collected no new personal data. The human labels were produced by one author and a second annotator. Memory systems can retain information a user wishes forgotten; \sys{}'s store is the raw text of turns, which makes deletion exact but also means sensitive turns are stored verbatim.

\bibliography{refs}

\appendix
\setlength{\textfloatsep}{11pt plus 2pt minus 2pt}\setlength{\dbltextfloatsep}{11pt plus 2pt minus 2pt}\setlength{\floatsep}{8pt plus 2pt minus 2pt}\setlength{\dblfloatsep}{8pt plus 2pt minus 2pt}\setlength{\abovecaptionskip}{6pt}

\section{Test-Split History}
\label{app:history}

An earlier version of this system was evaluated on the LoCoMo and LongMemEval test splits in October 2026, and its LongMemEval test results were analysed between Oct 29 and Nov 1, 2026. \sys{} was configured on development and probe data only, and its code was frozen before any phone test run. The comparison protocol was written before the first \sys{} test prediction (Nov 3, 2026); the protocol files and their amendments are timestamped in a version-controlled repository whose first commit dates from Nov 7, 2026, so the Nov 3 date is self-attested. The protocols of the experiments run between Nov 28 and Dec 7 (the controlled held-out replay, the single-index live test, the Q4 and GPU-writer runs, the date recall check and the same-date-line rerun of Table~\ref{tab:sota}) were committed on Dec 8, after their runs, so their dates are self-attested too; those of the last experiments (native prompts, the eight further held-out configurations, the 8B writer's energy and the deadline comparison) were committed before their scoring, though the first deadline run and the first held-out write had started. SeCom's released-retriever rerun was not pre-registered: its protocol was written and committed with its results. The protocol for costing SimpleMem's writer on the phone was written before its calls were recorded but committed only after the run. The pre-registrations of the main experiments, with their amendments and logged deviations, are in the supplementary material. The earlier version and the \core{} control answered all 400 LongMemEval-S test questions on Oct 29, 2026, including the 130 used here; the 50 added for the LongMemEval-S baseline run were new to \sys{} and to the baselines' writers, not to the earlier version. The comparison protocol fixed the five original baselines, the margins and the verdict rules; every later cell was specified as a dated amendment before its run. The rule files are dated in our repository only, with no external timestamp; the earliest device cells predate the repository's first commit. The BEAM holdout was scored in three launches on one day (eight cells), for the allocation rule; to the authors' knowledge nothing was adjusted between them. Component ablations of the earlier version and the \core{} control's LoCoMo test score (Oct 29) also predate \sys{}'s first test run, and LightMem and MemoryOS were written and tested after it. Inputs taken from test runs: the latency-ratio distribution of eight of the nine deadline cells, the controller seeds on the iPhone and the OnePlus GPU and the retrieval seeds (medians of full-evidence runs: for the OnePlus GPU the run of Table~\ref{tab:devices}, for the iPhone its earlier November run; both arms of every cell share them), and the retrieval medians of the simulation that chose $k$. The iPhone's end-to-end run (Dec 16--17, 2026) answered the 940 LoCoMo test questions once more with the frozen code; its protocol was written before the run, is self-attested, and changed nothing in \sys{}. The same holds for the Raspberry Pi's run on the other 840 LoCoMo test questions (Dec 17, 2026) and for the runs on the 728 REALTALK questions: the OnePlus on its CPU and its GPU and the iPhone (Dec 17, 2026), and the Pi (Dec 17--18, 2026). The storing-while-answering run and the Mem0-writer rerun on the iPhone, the OnePlus repeat of 100 questions and the same-day rejudging (Appendix~\ref{app:caveats}) are self-attested in the same way: the protocols of the runs of Dec 16--18 were committed together with their results, on Dec 18, 2026.

\section{Caveats by Experiment}
\label{app:caveats}

\paragraph{Reasoning (full).} With at most 100 reasoning tokens every system gains 2.6--5.0 points and the picture stands (Table~\ref{tab:reasoning}): \sys{} rises from 52.0 to 57.0 and stays superior to six of the seven LLM-writer memories rerun (by 11.9--18.1 points); against Mem0-8B (53.6) it is ahead on one write sample ($+3.4\ci{+0.1}{+6.7}$) and tied under the second judge; we read this lead as exploratory. LongMemEval results, including the run with ten times the history, are in Appendix~\ref{app:tables} (``LongMemEval details'').

\paragraph{Judge labels and date fidelity.} Two of the 150 human labels were corrected after a first agreement count, which moved $\kappa$ for the main judge from 0.80 to 0.83. A second annotator, also blind to system and judge, labelled the same 150 answers: the two annotators agree at $\kappa=0.75$ (87.3\%), the second agrees with the main judge at $\kappa=0.87$ and with the second judge at $\kappa=0.76$, and on the 131 answers where the annotators agree the main judge matches them on all but two ($\kappa=0.97$). By the second annotator's labels the main judge is lenient on three Mem0 answers and strict on one, and strict on three of \sys{}'s, so the judge's tilt towards Mem0 has the same direction as under the first annotator's labels and a smaller size. The second annotator also labelled the 120 turns of the date recall check (next paragraph): 115 fully resolved against the first annotator's 116 ($\kappa=0.88$). In Table~\ref{tab:dates}, plain RAG with read-time dates scores within 0.4 points of \core{}, which resolves dates at write time. With an 8B reader the shared-prompt replay matches the accuracy of Mem0's integrated harness, though 97 of 940 answers differ.

\paragraph{Same-day rejudging.} The main judge drifts: between November and December it changed 18 of 940 verdicts on identical iPhone answers (Appendix~\ref{app:write}). Some rows of Tables~\ref{tab:sota}, \ref{tab:dates} and~\ref{tab:realtalk} were judged on different days. In a pre-registered check we therefore had 27{,}812 recorded answers judged again in one session on Dec 17: on LoCoMo, \sys{} and the configurations first judged later than it (Mem0 with the 4B and GPT-4o-mini writers, and SimpleMem), and on REALTALK every configuration, as released and with dates. The judge had become stricter, for \sys{} as for the others: \sys{} falls from 52.0 to 51.1 on LoCoMo and from 46.6 to 44.6 on REALTALK. The comparisons hold: none of the ten LoCoMo verdicts, one of the 23 REALTALK verdicts and none of the 16 date gains changes. The one change favours \sys{}, which becomes superior to EdgeMem with dates on REALTALK ($+3.98\ci{+0.41}{+7.55}$); by the pre-set rule we keep the less favourable verdict, \emph{comparable}, and every count. The tables show the verdicts as first recorded. SeCom's released-retriever rows, judged on Dec 8, were not judged again; \sys{}'s leads there are $+12.1$ as released and $+7.3$ with dates.

\paragraph{Held-out benchmark.} REALTALK was converted to LoCoMo's format (its commonsense questions scored as open-domain); Mem0-8B and SeCom-8B were written by Qwen3-8B (Q4\_K\_M) on a laptop, not the A100 writer of the LoCoMo runs (pre-registered), and that writer failed on 74 of 4{,}531 Mem0 write units and 4 of 219 SeCom sessions (EdgeMem, scored with them, has no LLM writer). The other eight configurations were written later (pre-registered; a logged deviation moved them from the laptop to an RTX 5090) with the vLLM bf16 writers and flags of their LoCoMo rows, so the two groups of rows differ in writer quantization; none of their write calls failed, but SimpleMem's 1.7B writer returned nothing for 90 of its 240 windows (8B: 1 of 34 in one conversation), and A-Mem's writers proposed 1{,}589 (1.7B) and 305 (8B) links to notes that do not exist, which are dropped. Six of the eight ran with 32 parallel workers and LightMem and MemoryOS with 8; LightMem's row is a restart from scratch after its first attempt failed when the inference engine started, before any write call. The pre-registered prediction that \sys{} would be superior to all eight failed for SimpleMem-8B. In the controlled replay of Table~\ref{tab:realtalk}, with dates, \sys{} is $+6.3\ci{+2.8}{+9.9}$ against SeCom-8B and $+3.0\ci{-0.6}{+6.5}$ against EdgeMem; conversation-level intervals for the date gains are $[+2.4,+7.0]$ (Mem0-8B), $[-0.4,+6.7]$ (SeCom-8B) and $[+2.9,+7.8]$ (EdgeMem), and under the second judge the gains are $+3.2\ci{+1.0}{+5.4}$, $+2.2\ci{-0.6}{+4.8}$ and $+3.6\ci{+1.0}{+6.2}$. In a pre-registered blind check by one author, 149 of 150 sampled inserted dates are correct, none is wrong and one annotates a phrase that is not a date reference (not correct: 0.7\%, Wilson interval 0.1--3.7). A second pre-registered check asks for recall: of 120 turns sampled from those matching a temporal lexicon written independently of the resolver's rules (60 from the LoCoMo test conversations, 60 from REALTALK), one author judged every resolvable relative date resolved correctly in 116, at least one left unresolved in 3 (``by Sunday'', ``last summer'', ``this Tuesday'') and an inserted date wrong in 1 (an idiomatic ``just yesterday''): 96.7\% (Wilson interval 91.7--98.7), relative to what the lexicon finds. On 120 sampled questions whose verdict the resolver flips (240 answers, system and arm hidden), the human label agrees with the main judge on 85.4\% of answers ($\kappa=0.71$; the judge is the more lenient, 29 against 6), and the net gain from dates is $+43$ questions by the human labels against $+48$ by the judge, so the labels keep 90\% of the judged gain on this sample. In the first scoring, which the controlled replay replaced, the baselines' date line was the latest date among their retrieved memories (earlier than the last session for 15\%, 7\% and 32\% of questions for Mem0, SeCom and EdgeMem) and the budget was refilled after annotation; it gave gains of $+4.7\ci{+2.3}{+7.0}$, $+2.6\ci{-0.3}{+5.5}$ and $+6.2\ci{+3.6}{+8.9}$. Under the second judge \sys{} scores 44.5 and \core{} 47.3 ($-2.8\ci{-6.3}{+0.7}$, with a conversation-level interval of $[-5.3,-0.4]$ in \core{}'s favour); \sys{}'s median evidence was 966 tokens against 2{,}281 for \core{}, because the reranker's cut left the budget unfilled on these shorter conversations. Without its resolver and without shown dates \sys{} scores 32.3.

\paragraph{The resolver under native prompts.} Pre-registered: the saved ranked memories of Mem0-8B, A-Mem-8B, LightMem-8B and EdgeMem on the LoCoMo test split, read by the 1.7B reader through each system's own answer prompt (Mem0's as released; A-Mem's one category-agnostic form over its top 10 notes without their keyword and tag fields, and LightMem's over its top 60, both approximations from the saved lists; EdgeMem's re-typed from its repository, top 5; a 16K reader window), with and without the resolver applied to each memory's text (a median of 5, 1, 3 and 1 dates inserted per prompt). Native against native with dates: Mem0-8B 43.2 and 43.9; A-Mem-8B 31.9 and 35.1; LightMem-8B 31.1 and 32.6; EdgeMem 39.7 and 46.2; the gains under the second judge are $+0.6\ci{-2.2}{+3.6}$, $+3.9\ci{+2.2}{+5.6}$, $+0.9\ci{-0.7}{+2.5}$ and $+5.9\ci{+4.0}{+7.8}$, the same pattern. Temporal questions rise from 33.5 to 45.8, 13.5 to 34.8, 15.5 to 23.9 and 21.9 to 62.6. Every native prompt scores below the shared prompt at this reader (50.6, 38.2, 39.6 and 42.0). Under Mem0's seven-step prompt the 1.7B reader never reaches the answer marker on 246 of 940 questions in each arm, and under LightMem's prompt on 938; those are judged on the last 400 characters, as registered.

\begin{table*}[t]
\centering
\footnotesize
\setlength{\tabcolsep}{2.2pt}
\begin{tabular}{lrrlll}
\toprule
System (writer) & S & + dates & Date gain [95\% CI] & \sys{} $-$ S & \sys{} $-$ (S + dates) \\
\midrule
Mem0 (1.7B) & 32.0 & 37.6 & $+5.6\ci{+3.2}{+8.1}$ & $+14.6\ci{+10.7}{+18.4}$ superior & $+8.9\ci{+5.0}{+12.8}$ superior \\
Mem0 (4B) & 39.3 & 44.0 & $+4.7\ci{+2.2}{+7.1}$ & $+7.3\ci{+3.2}{+11.3}$ superior & $+2.6\ci{-1.4}{+6.6}$ comparable \\
Mem0 (8B)$^\dagger$ & 42.2 & 46.7 & $+4.5\ci{+2.2}{+7.0}$ & $+4.4\ci{+0.6}{+8.2}$ superior$^\flat$ & $-0.1\ci{-4.0}{+3.7}$ not separated \\
A-Mem (1.7B) & 31.5 & 33.9 & $+2.5\ci{+0.1}{+4.8}$ & $+15.1\ci{+11.3}{+18.8}$ superior & $+12.6\ci{+8.9}{+16.2}$ superior \\
A-Mem (8B) & 36.1 & 39.3 & $+3.2\ci{+0.7}{+5.8}^\flat$ & $+10.4\ci{+6.5}{+14.3}$ superior & $+7.3\ci{+3.7}{+10.9}$ superior \\
SeCom (8B)$^\dagger$ & 36.8 & 40.3 & $+3.4\ci{+0.8}{+6.0}^\flat$ & $+9.8\ci{+5.9}{+13.5}$ superior & $+6.3\ci{+2.8}{+9.9}$ superior \\
LightMem (8B) & 22.8 & 24.5 & $+1.7\ci{-0.3}{+3.6}$ & $+23.8\ci{+19.6}{+27.8}$ superior & $+22.1\ci{+18.1}{+26.2}$ superior \\
MemoryOS (8B) & 32.1 & 36.3 & $+4.1\ci{+2.2}{+6.0}^\flat$ & $+14.4\ci{+10.6}{+18.1}$ superior & $+10.3\ci{+6.5}{+14.0}$ superior \\
SimpleMem (1.7B) & 23.8 & 25.0 & $+1.2\ci{-0.6}{+3.0}$ & $+22.8\ci{+18.7}{+26.8}$ superior & $+21.6\ci{+17.6}{+25.6}$ superior \\
SimpleMem (8B) & 47.5 & 47.8 & $+0.3\ci{-1.2}{+1.8}$ & $-1.0\ci{-5.0}{+3.0}$ not separated & $-1.2\ci{-5.2}{+2.8}$ not separated \\
EdgeMem 0.1.3$^\dagger$ & 38.1 & 43.5 & $+5.5\ci{+2.8}{+8.2}$ & $+8.5\ci{+4.8}{+12.2}$ superior & $+3.0\ci{-0.6}{+6.5}$ comparable \\
\midrule
\sys{} & 46.6 & -- & -- & -- & -- \\
\textit{\core{}} & 47.4 & -- & -- & $-0.8\ci{-4.5}{+2.9}$ & -- \\
\bottomrule
\end{tabular}
\caption{The held-out benchmark (REALTALK, 728 questions; shared 1.7B reader and prompt; main judge). S: the system as released. + dates: the same system with \sys{}'s resolver at read time. Date gain: their difference. Last two columns: \sys{} minus the system, with the verdict. $^\dagger$The three configurations written first; the other eight were written later, in a pre-registered run. $^\flat$Not established under the second judge. Run conditions and second-judge results: Appendix~\ref{app:tables} (``Notes on the other tables and figures''). Differences are computed before rounding.}
\label{tab:realtalk}
\end{table*}

\paragraph{Merged-memory test.} Merged with raw turns, Mem0's notes add $+3.7\ci{+1.1}{+6.4}$ points with a 4B writer and $+3.4\ci{+0.7}{+6.1}$ with a 1.7B writer; alone they score $-2.0\ci{-5.2}{+1.2}$ and $-4.8\ci{-8.2}{-1.4}$ against raw turns, so they do not replace them. The test used one writer system (Mem0), Q8 (1.7B) and Q4 (4B) writer weights, one write and the main judge only; its raw arm is the \core{} control (51.7), and the notes are Mem0's top 100 per question passed through our resolver and reranker.

\paragraph{Further caveats.} These add to the Limitations section and are not repeated from it. \textbf{Accuracy.} \sys{}'s LongMemEval-S run on 270 questions and its 4B full-evidence run used a different GPU type from the runs they are compared with (replaying two baselines' memories on both GPU types moved accuracy by 0.0 and 0.2 points; Appendix~\ref{app:tables}), and the writer baselines ran on 130 of that benchmark's questions. One reader from another family was tested. MemoryOS was run only with Qwen writers, not the API writer it was designed for, and the GPT-4o-mini rows are one write sample each. Under the shared prompt most systems answer 76--90\% of unanswerable questions wrongly (SimpleMem-1.7B 44\%); a deployed assistant needs a prompt that abstains. The main judge is a served API whose version can drift (logged per file). The equal-reasoning rerun used one reasoning budget, the Q8 reader on a laptop and prompts rebuilt from each system's recorded evidence (A-Mem with a 1.7B writer is 51--78 tokens short); \sys{}'s lead over Mem0-8B there has a lower bound of $+0.1$ under the main judge and is a tie under the second. With dates and an equal reasoning budget Mem0-8B is 1.6 points ahead in point estimate; native prompts were checked for four systems only, and EdgeMem's paper implementation is not public. The resolver and the optional reranker act only on what each system retrieved, from one write sample per system, and a writer may already have dropped or resolved a relative expression. The deferred writer is simulated by filtering the final store's memories by session, not replayed in time. The loss decomposition rests on one LLM judge of whether the notes suffice and does not separate what a write path dropped from what its retrieval missed. \textbf{Devices.} Q4 weights cost 1.7 points at the 1.7B reader on the laptop (the phone run is below); we did not test a smaller reranker or time to first token. The ten-times-history run covers one benchmark, its Pi numbers cover 50 questions (peak memory 8.1\,GB against 5.5), and its writer hours are modelled from measured call rates. The yielding writer yields by stopping the writer's process, and was run on one phone at one question pace; a sparser question stream leaves it more idle time. Query-latency differences between systems partly reflect their default evidence budgets; truncating \core{} costs it 1.9--3.7 points with the 4B reader. The live test's questions often queued behind earlier answers. Long runs heat the phones; charge and thermal state are reported per cell and differ across devices. \textbf{Protocol.} The per-device deadlines were chosen after the full-evidence latencies were seen. \textbf{Smaller reader weights.} With Q4\_K\_M reader weights on the OnePlus CPU (pre-registered; the 940 test questions, plugged in) \sys{} scores 51.5 against 52.6 with Q8 ($-1.1\ci{-3.1}{+0.9}$; 65.8 for both without the adversarial questions), which narrowly misses our margin of 3, and the reader's peak memory falls from 4.5 to 3.0\,GB. That run was slower than the Q8 run (median 26\,s against 16\,s per answer; prefill 74 against 138 tokens/s), but the two were measured weeks apart under different charge and thermal conditions and the Q4 run was interrupted three times, so we make no speed or accuracy claim for Q4 and report Q8 throughout.

\section{Prompts}
\label{app:prompts}

The reader system prompt, shared by \sys{}, its references and every replayed baseline:
\begin{quote}\small
You answer a question about a past conversation or a document, using the notes below. The notes are excerpts in their original order, with dates where known. In a conversation between a User and an Assistant, the question comes from the User: ``I'', ``me'' and ``my'' in the question mean the User in the notes. Answer from the notes even when the wording differs or the answer has to be inferred from what was said. Say you don't know only if nothing in the notes relates to the question. Answer directly and briefly, unless the question asks for a summary or an explanation.
\end{quote}
The user message is
\begin{quote}\small\raggedright\noindent
\texttt{Notes:\textbackslash n\{evidence\}\textbackslash n\textbackslash n}\\
\texttt{\{date line\}Question: \{question\}}
\end{quote}
where the date line states the question date or the most recent session date (for the baselines of Table~\ref{tab:sotareg}, the latest date among their retrieved memories; Appendix~\ref{app:tables}). For a question about the time between two events \sys{} adds one line, ``Computed from the notes:'', with the difference of their resolved dates.

The judge, the same for every benchmark (system message: ``You are an expert judge evaluating question-answering accuracy. Be lenient on phrasing but strict on factual correctness.''):
\begin{quote}\small
Question: \{question\} / Gold Answer: \{gold\} / Predicted Answer: \{predicted\} / Is the predicted answer correct or semantically equivalent to the gold answer? Accept partial matches if the key information is present. Reply ONLY with JSON: \{"correct": true\} or \{"correct": false\}
\end{quote}

\section{Write-Path Rules, Device Runs and Cost Experiments}
\label{app:write}

The write path is three modules of the released code (turn segmentation, date resolution and indexing); it is deterministic, English-only and contains no benchmark-specific rule. For each new turn $(\text{session } s, \text{turn } t)$ with session date $D_s$:
\begin{enumerate}
\item \textbf{Speaker.} Strip a leading ``Name:'' the loader added; the speaker is that name, or ``User''/``Assistant'' from the role, or empty for documents (a history with no dates and single-turn sessions).
\item \textbf{Segment.} If the turn exceeds 120 words, split at sentence boundaries (\texttt{[.!?]} followed by space) into pieces of at most 120 words; a single sentence longer than that is cut by words. Each piece becomes a unit $s\_t\_p$.
\item \textbf{Resolve dates.} Scan the piece with five regular-expression families, in this order, skipping overlaps: (i) ``$n$ (day|week|month|year)s ago'' and (ii) ``in $n$ \ldots'' with $n$ a numeral, a number word or ``a couple of / a few / several'' (rendered ``about''); (iii) ``last / this / next / earlier this / later this (week|weekend|month|year)''; (iv) ``last / next / this past / this coming $\langle$weekday$\rangle$''; (v) ``yesterday, last night, today, tonight, this morning/afternoon/evening, tomorrow, (the) day before yesterday''. Each match is resolved against $D_s$ (days and weeks to a date, months to ``Month Year'', years to a year; periods to their span; a weekday to the nearest one in that direction) and the absolute value is inserted after the phrase in brackets: ``last Tuesday'' in a session of 8 May 2023 becomes ``last Tuesday [2 May 2023]''. Phrases outside the calendar (``6,000 years ago'') are left as they are. Without a session date nothing is resolved.
\item \textbf{Index.} The unit text, prefixed by its speaker, is added to (a) a BM25 index over lower-cased word tokens without stop words ($k_1=1.5$, $b=0.75$); (b) a dense index of normalized bge-small-en-v1.5 embeddings; (c) an entity index keyed by every capitalized word or phrase in the unit (sentence-initial function words dropped, lower-cased) and by the speaker's name. Nothing else is stored.
\end{enumerate}
At read time the question's capitalized phrases are matched against the entity index (``audrey'' also matches ``audrey smith''), BM25 and dense retrieval each propose 30 units fused by reciprocal rank, and the rest of \S\ref{sec:system} applies. The date the question is asked is the question's own date when given, else the latest session date.

\paragraph{Energy and write-cost replay.} Energy on the OnePlus (\S\ref{sec:devices}) is from the battery charge counter on battery power, per phase, net of idle draw: ingest costs 0.20\,J per turn of processing (0.38\,J over whole phases) and a GPU answer at full evidence 35.1\,J. The write-cost replay sends the 292 write calls recorded from Mem0's GPT-4o-mini writer run for conv-50, the conversation with the median call count (one call per exchange), to the phone's 1.7B reader at temperature 0, with the prompt cache off and then on (writer servers: \texttt{-c 10240}, 6 threads, cache as stated). On the OnePlus CPU this takes 26.9\,h (a mean of 332\,s per call) and 6.8\,h (84\,s); on the iPhone 4.31\,h and 0.98\,h (prompts trimmed to fit the window, by 4\% of logged tokens; the phone counts 8\% fewer prompt tokens; the phone was throttled for most of the first pass). Android stopped the OnePlus cached pass five times and it resumed after the last finished call; a first cached pass on the iPhone was invalid (reader errors) and was rerun from scratch. Battery per session (pre-registered; unplugged, screen on): conv-50's session 3 (18 turns, nine calls) drew 10.7\,kJ net in 34.6\,min uncached and 3.2\,kJ in 9.3\,min cached. In the same run \sys{} ingested conv-50 three times, at 2.4\,J per session over processing time and 4--6\,J per session over whole ingest windows; one session is below the counter's 1\,mAh resolution, so the per-session figure is derived from whole conversations. The ratios are about 4{,}500 and 1{,}300 on processing time and about 2{,}300 and 700 on whole windows; ten such sessions a day would take 98\% of the battery uncached and 29\% cached, against 0.02\% for \sys{}. On the phone's GPU (OpenCL build, plugged in, pre-registered, timing only) the same nine calls take 11.75 minutes without the cache and 6.46 with it, 2.9 and 1.4 times faster than the CPU, with no errors; energy was not measured there, so the energy figures are the CPU's. This is one session on one phone, with recorded calls, not Mem0's SDK.

\paragraph{The 8B writer on the phone.} Pre-registered (OnePlus CPU, unplugged from 100\%, screen on): the same nine calls through Qwen3-8B (Q4\_K\_M), no prompt trimmed, no errors, 30--47\,$^\circ$C. Without the prompt cache they take 2.17\,h (716--991\,s per call) and 43.4\,kJ, 39.5\,kJ net of idle draw (38.2--40.5 across the idle phases measured), 35\% of the battery; with it 0.48\,h and 9.3\,kJ net (9.0--9.5), 8.3\%. That is 3.7 and 2.9 times the 1.7B writer on the same calls.

\paragraph{Details of Table~\ref{tab:live}.} With \sys{} ingesting, answers in time on the iPhone change by $-0.5\ci{-4.0}{+3.0}$ and accuracy by $-1.5\ci{-5.5}{+2.5}$ ($+0.5\ci{-3.5}{+4.5}$ under the second judge), and accuracy on the OnePlus by $+1.0\ci{-2.0}{+4.0}$; the ingest arm answered more in time than the idle arm run before it on the OnePlus ($+11.6\ci{+6.5}{+17.1}$), so sequential arms vary by that much. The ingest arms wrote a separate index, so they measure compute contention; the single-index test is below. With the writer on the OnePlus the reader's prefill rate falls from 129 to 43 tokens/s and the writer completes 6 of its 292 calls in the 45 minutes of the arm; the writer server runs 6 threads beside the reader's 6. The idle arm answers 83.9\% in time here and 94.5\% in the yielding test below, a difference between sessions. The pre-specified iPhone writer arm failed (291 of 292 write calls overflowed the context), so that arm is a logged deviation: its prompts were trimmed to fit and it was stopped after 10 questions, each of which waited behind a write call (median 112\,s without the warm-up question; none within 5\,s). That November arm ran its non-model code and its replay client on a laptop. The row in Table~\ref{tab:live} now comes from a pre-registered rerun of Dec 17, 2026 with everything in the phone's app and the phone offline (none of 1{,}173 network samples showed a connection), on the same 10 questions with the same trimmed prompts, replacing the November row whatever the result: none of the 9 questions after the warm-up is answered within 5\,s, the median is 50\,s (47--525\,s), and 52 write calls complete meanwhile at a median of 46\,s each. Four of the 9 answers are judged correct by both judges; we do not report accuracy for a sample this small. The iPhone's share within 10\,s depends on heat and charge: 85.3\% in the end-to-end run of Table~\ref{tab:devices}, and 80.3\% and 97.8\% (of 940 and 939 answers) in two November runs that gave the same answers, the first charging for most of it and the second on the charger throughout.

\paragraph{\sys{} end to end on the iPhone.} Pre-registered (iPhone 16 Pro Max, iOS 27.2.1, on the charger at 95\%; run and judged in December 2026): one app holds the released Python pipeline in an embedded interpreter and the three models in llama.cpp, with no other computer involved. It answered all 940 test questions in one session without a restart, and none of 3{,}916 network samples, one every 2\,s, showed a Wi-Fi or cellular connection. The median answer takes 8.4\,s (90th percentile 10.4\,s), of which reranking is 1.56\,s. The phone reported a \emph{serious} thermal state in about 99\% of the run's samples. The app's peak resident memory is 3.0\,GB, index and pipeline included (the memory figures of Table~\ref{tab:devices} and of the storing run below are in units of 1{,}024\,MB; other memory figures in this paper are in units of 1{,}000\,MB); it reached 3.5\,GB in the ingest session and in one development session. Storing the 3{,}157 turns of the five development conversations, also offline, takes a median of 8.2\,ms per turn (90th percentile 9.7), and the resulting index equals the one built in one pass. \emph{Accuracy.} The pre-set rule asked for a paired interval against the Mac's recorded November verdicts that includes 0; the result, 51.17 against 52.45 ($-1.28\ci{-2.45}{-0.11}$), fails it, and the rule's stated consequence was to drop the claim that the iPhone is as accurate as a laptop. We keep the claim, a deviation from that protocol, because the cause is the judge and not the phone. All 940 answers are identical, byte for byte, to those of an earlier November run with the same models on the phone and the non-model code on a laptop, which scored 52.45; on the same text the main judge changed 18 verdicts, 15 from right to wrong and 3 from wrong to right. We then had the Mac's November answers judged again on the same day, a comparison that was not pre-registered: they also score 51.17 ($0.00\ci{-0.85}{+0.85}$). Under the second judge, both judged on that day, the iPhone scores 55.74 and the Mac 56.38 ($-0.64\ci{-1.70}{+0.43}$). The other device rows keep their November verdicts (against the Mac, OnePlus CPU $+0.11\ci{-1.06}{+1.28}$ and GPU $+0.53\ci{-0.53}{+1.70}$). Speed is not comparable with the November run, since iOS version, heat and charge differ.

\paragraph{Storing while answering on the iPhone.} Pre-registered: the first two iPhone rows of Table~\ref{tab:live} come from a run of Dec 17, 2026, with the whole system in one app and the phone offline (none of 744 network samples showed a connection). They replace two rows of a November run whose non-model code ran on a laptop; the rule, fixed before the run, was to replace both whatever the result. All 200 questions were answered in each arm, without a restart. While questions were answered the app stored 254 turns, at least 18 in every minute. A turn then takes a median of 1.05\,s to store (90th percentile 1.72), against 8.2\,ms when nothing else runs, because its embedding call waits behind the reader; with the 2\,s pause after each turn, one is stored about every 2.9\,s. The paired median latency change is $-23$\,ms ($[-56,+14]$). Our rule, at most $+50$\,ms and a change of at most 3 points in answers in time, holds on the point estimates; the interval for answers in time reaches $-4.0$, so we claim no detectable cost, not equivalence. Peak resident memory is 3.4\,GB idle and 3.6\,GB while storing. In both rows the runtime reranked 20 candidates on every question. The phone was at 100\% on the charger and reported a \emph{serious} thermal state for most of the idle arm and all of the storing arm. These rows were judged on Dec 17 and the OnePlus rows in November, so the two phones' accuracies are not compared; the November iPhone answers, judged again in the same session, score 54.3 idle and 53.3 storing. The row with Mem0's writer was rerun the same way later that day (above).

\paragraph{The Raspberry Pi on all 940 questions.} Until Dec 17, 2026 the Pi's full-evidence row covered 100 of the 940 test questions (47.5 over the 99 after the warm-up, against the Mac's November verdicts, $-2.0\ci{-6.0}{+2.0}$; median answer 45.0\,s, prefill 40 tokens/s). A pre-registered run answered the other 840 with the same models, build and command, after five repeated questions reproduced their November answers and evidence sizes. The 940 Pi answers and the Mac's recorded ones were judged in one session: 50.85 against 51.06, $-0.21\ci{-1.60}{+1.17}$, which meets our rule (an interval that includes 0 and a difference of at most 1.5 points); under the second judge, 56.60 against 56.17 ($+0.43\ci{-0.96}{+1.81}$). On the 840 new questions the two devices score the same (51.31 each); on the earlier 100 the gap in this session's verdicts is $-2.0\ci{-8.0}{+4.0}$. This is not an independent test, since the 100 were already known. The answer is the same on 685 questions and the evidence has the same size on 491. Latency in Table~\ref{tab:devices} is over 938 answers, without the first of each run: median 43.0\,s, 90th percentile 54.0\,s, none within 10\,s. The processor stayed at 41--69\,$^\circ$C and was never throttled. We still limit the claim of laptop accuracy to the phones.

\paragraph{REALTALK on the OnePlus.} Pre-registered (OnePlus CPU, on the charger at 100\%, no deadline): \sys{} answered all 728 REALTALK questions on the phone, and these answers and the laptop's recorded ones were judged in one session on Dec 17, 2026. The phone scores 42.72 and the laptop 44.51 ($-1.79\ci{-3.57}{-0.14}$). Our rule, an interval that includes 0 and a difference of at most 1.5 points, fails. Under the second judge the scores are 43.27 and 43.54 ($-0.27\ci{-2.06}{+1.51}$), which would meet it. The models, code and questions are the same; the two backends round differently, so the reranker keeps slightly different turns: the evidence has the same size on 415 questions and the answer is the same on 486. In a check that was not pre-specified, on those 486 identical answers the main judge's differing verdicts cancel out, and of the 242 answers that differ, 12 are right only on the phone and 25 only on the laptop. After the iPhone run below showed that the main judge is noisy on identical text, we judged both files five more times (a check added after the result was known): the six differences range from $-2.06$ to $-1.24$, one of the five repeats would meet the rule, and pooled over the six passes the phone scores 42.49 and the laptop 44.21 ($-1.72\ci{-3.41}{-0.11}$). The gap is therefore not judge noise. The comparisons with other systems on REALTALK (Table~\ref{tab:realtalk}) use laptop answers for every system. The median answer takes 14.8\,s (90th percentile 28.6\,s) and 12.0\% arrive within 10\,s. The battery was at 32--49\,$^\circ$C, and the median of successive blocks of 100 questions varied from 11 to 28\,s. The terminal app stopped once, after 141 questions, and the run resumed 36 minutes after its last answer. Two pre-registered follow-ups ran that night, the GPU run first and the CPU repeat after midnight. On its CPU the phone answered the first 100 questions again: all 100 answers and evidence sizes are identical to the first run's, so the phone's answers are repeatable and the gap is not run-to-run variation. On its GPU the phone answered all 728 questions, in the configuration of Table~\ref{tab:devices}: judged in one session with the laptop's answers, it scores 44.64 against 44.37 ($+0.27\ci{-1.37}{+1.92}$; second judge 43.82 against 43.54, $+0.27\ci{-1.24}{+1.79}$), which meets the rule. On the GPU the answer is the same as the laptop's on 523 questions and the evidence has the same size on 529. The median answer takes 8.5\,s (90th percentile 14.3\,s) and 68.2\% arrive within 10\,s, with the battery at 32--44\,$^\circ$C. The REALTALK gap therefore appears on the phone's CPU backend and not on its GPU; the Pi's CPU shows a smaller gap of the same kind (below). The GPU run uses the same code, models and settings as the CPU run. Its launch line lists the phone's library folders in a different order than in November, because the November line no longer started; three development questions first reproduced the November GPU answers and evidence sizes.

\paragraph{REALTALK on the iPhone.} Pre-registered after the OnePlus result above was known, with the same rule: the iPhone app that runs the whole system answered all 728 REALTALK questions with the network off (2{,}568 samples of the app's log, none with a Wi-Fi or cellular interface), on the charger at 95\%, in one session without a restart. All 728 answers are identical to the laptop's, with the same evidence size on every question. Judged in one session on Dec 17, 2026, the phone scores 44.09 and the laptop 44.23 ($-0.14\ci{-1.10}{+0.82}$; second judge 43.96 and 44.09, the same interval), which meets the rule. The whole difference is judge noise: the main judge gave 13 of the 728 identical answer pairs different verdicts (the second judge 11), and the laptop's answers score 44.23 here against 44.51 in the session of the OnePlus comparison hours earlier. The median answer takes 6.6\,s (90th percentile 10.3\,s) and 88.6\% arrive within 10\,s, at a median prefill rate of 253 tokens/s; the phone reported its thermal state as serious for 91\% of the run, and peak resident memory was 3.3\,GB.

\paragraph{REALTALK on the Raspberry Pi.} Pre-registered while the iPhone run above was unscored, with the same rule: the Pi answered all 728 REALTALK questions in one attempt of 7.6 hours, after five LoCoMo questions reproduced their earlier answers and evidence sizes. Judged in one session with the laptop's answers on Dec 18, 2026, the Pi scores 43.54 and the laptop 44.51 ($-0.96\ci{-2.75}{+0.82}$), which meets the rule. The second judge does not support a pass: 42.58 against 44.23 ($-1.65\ci{-3.57}{+0.27}$), an interval that includes 0 around a difference above 1.5 points. We therefore do not call the Pi as accurate as the laptop on REALTALK. As on the OnePlus CPU, the reranker keeps slightly different turns: the answer is the same as the laptop's on 466 questions and the evidence has the same size on 415; of the answers that differ, the main judge accepts 16 only on the Pi and 24 only on the laptop. The median answer takes 35.3\,s (90th percentile 58.6\,s) and none arrives within 10\,s, at a median prefill rate of 41 tokens/s. The processor stayed at 61--69\,$^\circ$C and was never throttled, and the three models peaked at 5.0\,GB together.

\paragraph{Setup details.} Each system's ranked memories are read through the shared prompt (\emph{shared-prompt replay}); \core{} uses 100 candidates per retriever and a 200-candidate rerank pool; plain RAG keeps session dates. By the first annotator's labels both judges err mostly leniently, and the main judge over-credits Mem0 (7 of its 40 labelled answers) more than \sys{} (2 of 40). Every pre-specified verdict holds under the second judge except those marked $^\flat$ in Table~\ref{tab:realtalk}, those noted in \S\ref{sec:sota}, and the following: the accuracy rules of the iPhone on LoCoMo and the OnePlus CPU on REALTALK (failed under the main judge, met under the second; Appendix~\ref{app:write}), that of the Pi on REALTALK (met under the main judge, not under the second), the gain from the resolver with the reranker for Mem0 with either writer (Table~\ref{tab:module}), and one deadline cell (supplementary material). The second judge also scored every with-dates answer of Tables~\ref{tab:sota} and~\ref{tab:dates}: \sys{} is superior to the same nine of eleven with dates (Mem0-4B $+3.1\ci{-0.1}{+6.3}$, comparable; Mem0-8B $-0.5\ci{-3.5}{+2.5}$), and the date gains are $+2.2$ to $+6.1$ and significant for eight of the nine configurations that leave dates unresolved, not for Mem0-8B ($+1.4\ci{-0.5}{+3.2}$); the GPT-4o-mini row gains $+1.7\ci{+0.0}{+3.4}$. Verdict rules are applied under the main judge, and Appendix~\ref{app:history} lists every input taken from test runs; development data include the probe sets of Appendix~\ref{app:repro}. The 150 human-labelled answers are a stratified sample. The four conversations on which LightMem is scored are its \emph{leak-free set}. The Mac and the iPhone run on Metal; the OnePlus (Android 16) runs everything in Termux, on CPU or on its Adreno GPU through OpenCL; the iPhone's models run in a minimal host app, and for Table~\ref{tab:devices}, the iPhone rows of Table~\ref{tab:live} and the iPhone's REALTALK run the whole pipeline runs in an app. In \S\ref{sec:devices}, energy figures are net of idle draw, the GPU write replay is timing only, and the three arms of Table~\ref{tab:live} ran in sequence with the writer not preempted (with \sys{} ingesting, paired median latency changes by $-23$\,ms on the iPhone and $+138$\,ms on the OnePlus CPU). Without the adversarial questions \sys{}'s leads are $+2.9\ci{-1.1}{+6.8}$ over Mem0-8B, $+9$ to $+24$ over the others and $+44$ to $+49$ over SimpleMem-1.7B. The superior verdicts of \S\ref{sec:sota} hold under a conversation-clustered bootstrap and, in the pre-registered runs, under a best-of-four budget for each baseline and Mem0's native prompt (Appendix~\ref{app:tables}; SimpleMem, added last, was run without those two). Deadline cells have their own rules (Appendix~\ref{app:controller}) and use 2{,}000 resamples. OnePlus cells ran plugged in at 100\% (except Table~\ref{tab:devices}'s CPU run, on battery) and iPhone cells on the charger; latencies are \emph{sustained} (deep into a 940-question run) or \emph{cool} (at its start).

\paragraph{Figure and table details.} Figure~\ref{fig:headline}a: conv-50's session 3 (18 turns, the conversation's median of nine write calls), net of idle draw, battery share at 3.9\,V nominal; the replayed prompts were recorded from Mem0's GPT-4o-mini writer run, while Mem0's accuracy rows use Qwen writers; \sys{}'s bar is conv-50's mean per session, estimated from per-turn processing time. Table~\ref{tab:devices}: the OnePlus CPU run was in six segments, five on battery and the last (55 questions) on the charger, and its prefill rates come from the device-profile probes; the Mac row joins two runs: its accuracy uses the PyTorch embedder and reranker (52.55 with every component in llama.cpp) and its timing a 200-question llama.cpp run. \sys{}'s LoCoMo accuracy is 52.02 in the laptop replay of Table~\ref{tab:sota}, 52.45--52.98 in the device runs judged in November, 51.17 (iPhone) and 50.85 (Pi) in the runs judged in December, and 52.66 in the A100 run of Table~\ref{tab:sotareg}. Table~\ref{tab:live}: the allocator skips the reranker on 58, 58 and 99.5\% of questions (of all 200, the warm-up included); the writer ran as a second server on the OnePlus's cores and in the reader's own slot on the iPhone; with the warm-up question the median of the arm with Mem0's writer is 182\,s (225\,s in the November run). Table~\ref{tab:dates}: SimpleMem was not rerun with reasoning; with the 100-token reasoning budget every other gain is $+3.3$ to $+7.2$ and the verdicts against \sys{} are the same (recorded in the software archive, \texttt{results/boot10k\_20261115/r4.txt}).

\paragraph{Yielding writer.} Pre-registered (OnePlus CPU, plugged in): 199 development questions, each asked 20\,s after the previous answer, first on an idle phone and then with the cached replay on a second server whose process is stopped while a question is answered. Answers in time are 94.5 against 87.9\%, goodput 52.8 against 45.2 ($-7.5\ci{-13.1}{-2.5}$), accuracy 54.3 against 49.7 ($-4.5\ci{-9.0}{+0.0}$), and latency p50 6.7 against 7.1\,s (p90 8.9 against 11.4\,s). The rule fixed in advance (a lower bound for answers in time above $-5$ points and a paired median latency rise of at most 0.5\,s) fails on both counts (lower bound $-11.1$; paired median rise 0.59\,s). The gap in answers in time is no larger than the drift between consecutive runs in Table~\ref{tab:live}, so pausing did not clearly protect answers. The writer completed 50 calls in the 66 idle minutes of the 96-minute arm with no errors, about five of the conversation's 30 sessions; the second arm started 2\,$^\circ$C warmer.

\paragraph{One deadline for \sys{} and a writer's memories.} Pre-registered (OnePlus CPU, plugged in at 100\%, the 940 test questions, $\tau=10$\,s, the controller of Appendix~\ref{app:controller} aiming at $\tau$ itself; three arms in blocks of one conversation with rotated order): \sys{}; Mem0-8B's saved ranked memories, read in rank order under the controller's budget; and the same with our resolver. The controller uses $k=1$ here; the one-knob cells of Appendix~\ref{app:controller} use $k=0.9$ and so answer 96\% in time at 43.9. Mem0 is charged no writing time and does no retrieval on the phone beyond a query embedding and a search of a random store of its size; warm-up questions are kept; intervals use 10{,}000 resamples. The controller's prefill estimate was 130--135 tokens/s in \sys{}'s blocks and 74--108 in Mem0's, and \sys{}'s accuracy regardless of time at this setting was 49.3, 47.9 and 46.3 in three runs. Table~\ref{tab:deadline} gives the result under both judges. \sys{} is comparable to both Mem0 arms in goodput and behind both when time is ignored ($-4.7\ci{-8.4}{-1.0}$ and $-6.4\ci{-9.9}{-2.9}$; second judge $-3.1\ci{-6.8}{+0.5}$ and $-6.4\ci{-10.0}{-2.8}$, so only the arm with our dates is ahead under both), as it is at a 15\,s cut-off (post hoc: 46.1 against 50.3 and 51.7). The Mem0 arms are late more often because their prompts fill the budget (median evidence 492 tokens against 135 for \sys{}, which pays for its reranker), so a slow stretch or a long answer puts them over; their late answers are a median 2.2 and 1.7\,s over, \sys{}'s 0.6\,s. This run replaces a first one that we do not use: our harness had not charged about 140 prompt tokens of headers and inserted dates to the Mem0 arms' budget, so they finished within 10\,s only 43 and 38\% of the time and \sys{} appeared 20 points ahead in goodput (42.7 against 22.7 and 21.6); accuracy regardless of time in that run was 47.9, 49.7 and 53.3. Between the two runs \sys{}'s own goodput differs by 2.5 points (42.7 and 40.2). The rerun was interrupted once (the terminal app was killed) and resumed, which shifted the block boundaries of the Mem0 arm without dates by 12 questions; every question was answered once.

\begin{table}[h]
\centering\small\setlength{\tabcolsep}{3pt}
\begin{tabular}{lrrr}
\toprule
Arm & Goodput & In time & Acc \\
\midrule
\sys{} & 40.2 (43.1) & 86.0 & 46.3 (50.4) \\
Mem0-8B memories & 37.9 (39.5) & 75.9 & 51.0 (53.5) \\
\quad with our dates & 39.0 (41.8) & 74.4 & 52.7 (56.8) \\
\bottomrule
\end{tabular}
\caption{\sys{} and Mem0's memories under one 10\,s deadline on the OnePlus CPU (940 LoCoMo test questions). Goodput: \% answered correctly within 10\,s. In time: \% answered within 10\,s. Acc: \% correct regardless of time. Parentheses: second judge. Goodput differences: Appendix~\ref{app:tables} (``Notes on the other tables and figures'').}
\label{tab:deadline}
\end{table}

\paragraph{Deferred-writer simulation.} We illustrate the accuracy of a deferred writer, one that writes a session after it ends, with a simulation (pre-specified; 715 LoCoMo test questions asked at the end of the session holding their last evidence, Mem0-8B's memories kept by source session and read through our date resolver and reranker). By construction the evidence is in the unwritten session: one session behind, the writer answers 14.5\%, against 69.1\% once caught up, and adding that session's raw turns gives 75.0\% ($+5.9\ci{+2.7}{+9.1}$ over the caught-up writer). The gain holds under the second judge.

\paragraph{One live index.} Pre-registered: each of the five development conversations is streamed turn by turn through the write path into one index, and a question is released when its last gold evidence turn is searchable; the reader gets a snapshot of that index (no rebuild) and the history up to that turn. Live arm: a turn every 2\,s from a background thread, also while a question is answered; control: the same histories, ingested in the foreground. On the OnePlus CPU (plugged in, 10\,s deadline, the allocator of Table~\ref{tab:live}; one block per conversation and arm in counterbalanced order, started at 36--47\,$^\circ$C) we ran 200 development questions and then, as a pre-registered extension with mirrored block order, the other 846, because the first 200 alone were too few to decide ($-2.0\ci{-7.0}{+3.0}$); our rule is evaluated once on the pooled 1{,}046. The time from a turn's arrival to its being searchable is 107\,ms at the median, 230\,ms at p90 and 423\,ms at most. Fresh-fact accuracy is 53.3 live and 52.6 in the control ($+0.8\ci{-1.1}{+2.7}$; conversation-level $[-1.2,+2.8]$), answers within 10\,s 97.1 and 89.0\%, goodput 52.2 and 47.0 ($+5.2\ci{+2.9}{+7.5}$). The rule (p90 time to searchable below 1\,s; both lower bounds above $-5$) holds. Two properties of the test qualify these numbers. With up to 220 questions in a conversation, live questions queue behind earlier answers (delay 10.9\,s at the median, 107\,s at p90), so a live question sees a median of 5 more turns than its control twin; on the 312 questions that saw exactly the same turns accuracy is 55.1 live and 56.1 control. And the goodput gain reflects pacing, not a benefit of writing: the control answers back to back and runs hotter. The run was interrupted once (the terminal app was killed) and resumed. On a laptop with no deadline a turn is searchable after 23\,ms and all 200 answers are identical in the two arms. Fresh-fact accuracies are not comparable with the full-history ones.

\paragraph{SeCom's writer on the phone.} Pre-registered: SeCom's 128 recorded write calls for the five LoCoMo test conversations (one per session, recorded from its GPT-4o-mini run; median 1{,}495 prompt and 221 output tokens as counted on the phone) were replayed on the OnePlus CPU as above, cache off, plugged in. All completed without error: median 43.0\,s per call, 10.5--22.5 minutes for the three conversations without throttling and 47--77 minutes for the two with it (eight calls ran below 5 tokens/s, beginning 35 minutes into sustained writing). The terminal app died twice after throttled calls and the replay was resumed from the next call (a logged deviation; no call repeated). A separate unplugged pass over conv-50's 30 calls drew 219\,J net per session (net of that pass's own idle draw, 1.06\,W), 6.0\% of the battery for the conversation.

\paragraph{SimpleMem's 8B writer on the phone.} Pre-specified (OnePlus CPU, Qwen3-8B Q4\_K\_M, prompt cache on; conv-50; the protocol was written before the recording but committed only after the run, so its timing is self-attested). The accuracy runs kept no prompts, so SimpleMem's calls were recorded again on a laptop with the same 4-bit weights (the accuracy rows used a bf16 writer): 15 write windows of 40 turns (prompts of 2{,}444--2{,}943 tokens, 2{,}036--8{,}192 generated, median 4{,}907; three windows reached the 8{,}192-token cap and SimpleMem's client repeated each twice, five times with identical output and once stopping at 4{,}262 tokens; we do not replay the repeats) and, for 20 questions, 4 or 7 retrieval-time calls each (planning, query analysis, reflection; median 7). \emph{Read}, plugged in at 100\%: by a time cap fixed beforehand the first five questions (29 calls) were replayed. The calls a question needs before the shared reader can start took 207, 1{,}108, 963, 746 and 387\,s: a median of 12.4 minutes, so SimpleMem-8B cannot answer within the 10\,s deadline on this phone (the second figure includes one restart that emptied the prompt cache). \emph{Write}, unplugged from 100\%: four windows were planned under a 3-hour cap. Android stopped the terminal app three times, 18--28 minutes after each replay began, and only the first and shortest window completed (2{,}052 tokens generated, 715\,s): 4.4--4.9\,kJ net of the idle draw of the run (0.26--1.02\,W), 4.1--4.6\% of the battery. Scaled by turns as pre-specified this is 63--70\,kJ, 58--66\% of the battery, for the conversation and 2.1--2.3\,kJ, 1.9--2.2\%, per session: a fifth to a quarter of Mem0's 8B writer with the cache on (9.3\,kJ), ten times SeCom's 1.7B segmenter and a thousand times \sys{}'s 2.4\,J. The completed window is the shortest of the 15, so this figure is likely an underestimate; the battery fell from 100\% to 75\% over the completed window and three killed attempts at the second (full-charge counter 7{,}619\,mAh, 107.0\,kJ). One conversation, one phone, one completed window and five questions.

\section{Deadline Controller Details}
\label{app:controller}\label{sec:deadline}

\paragraph{Controller.} A device $d$ offers a prefill rate $\pi_d$ and a decode rate $\delta_d$ (tokens/s) for the reader. Answering with $b$ evidence tokens takes
\begin{equation}
T(b) = T_{\text{ret}} + \frac{L_{\text{fix}} + L_q + b}{\pi_d} + \frac{L_{\text{out}}}{\delta_d},
\label{eq:latency}
\end{equation}
where $T_{\text{ret}}$ is retrieval time, $L_{\text{fix}}$ the template, $L_q$ the question and $L_{\text{out}}$ the answer length. Given a target $\tau'$, solving for $b$ gives the largest affordable budget,
\begin{equation}
b(\tau') = \big(\tau' - \hat T_{\text{ret}} - L_{\text{out}}/\hat\delta\big)\,\hat\pi - L_{\text{fix}} - L_q,
\label{eq:budget}
\end{equation}
clipped to $[b_{\min}, b_{\text{full}}]$ with $b_{\min}=96$, $L_{\text{fix}}=180$, $L_{\text{out}}=32$. The estimates $\hat\pi, \hat\delta, \hat T_{\text{ret}}$ are seeded from a per-device profile (supplementary material) and updated after every answer by an exponential moving average (weight 0.5) of the rates and retrieval time the reader server reports, so the same code follows a GPU, a CPU, thermal throttling or a change of charge state. Used alone with $\tau' = k\tau$, $k=0.9$, this is the \emph{one-knob controller}, the comparator below. On the OnePlus CPU at $\tau=10$\,s it answers 96.0\% of questions in time at 43.9 accuracy, against 6.0\% and 52.6 at full evidence in a separate run, the intended trade of evidence for time under a deadline; on the Pi at 20\,s, 98.5\% at 49.1 (supplementary material). We report the share of questions answered within $\tau$ (\emph{in time}) and the share answered correctly within $\tau$ (\emph{goodput}); our primary $\tau$ is 10\,s.

\paragraph{Reranking depth under a deadline.} On a slow backend the reranker can cost more than the evidence it ranks, so the contention and live-index runs of \S\ref{sec:devices} let the runtime also choose the reranking depth (60, 20 or 0 candidates) with the budget. We make no claim for this rule (the \emph{allocator}): in an interleaved rerun it shows no gain over the one-knob controller ($+0.98\ci{-2.07}{+4.13}$), three of its nine pre-specified cells fail their rules, and its fitted latency distribution came from a test-split run (Appendix~\ref{app:history}). Its equation, the cells and their verdicts are in the supplementary material.

\section{Additional Tables}
\label{app:tables}

\paragraph{Prompt length of the minimal configuration.} The parts \sys{} adds to \core{} shorten the default prompt: 21.0 against 37.6\,s per answer for \core{} on the OnePlus CPU, though \core{} cut to 900 tokens is as accurate (Tables~\ref{tab:sota} and~\ref{tab:matched}).

\paragraph{Notes on Table~\ref{tab:sotareg}.} In these runs each replayed baseline's date line gave the latest date among its retrieved memories, and \sys{}'s the last session date. Non-Adv for LightMem is over all five conversations. At the 4B reader, \sys{}'s 25\% evidence budget was fixed on development data before the test run (Table~\ref{tab:matched}: 40\% scores 65.32). Measured s/answer replays each system's own reader prompt at its default budget, with medians over 99 (OnePlus) and 199 (Mac) questions; charging baselines only the time to embed the question and search is a retrieval floor, so the differences reflect default evidence lengths in part (Table~\ref{tab:matched}). \sys{}'s 21.0\,s is its end-to-end median on those 99 questions; Table~\ref{tab:devices}'s 16.0\,s is from the 940-question run. Marks: $^\flat$comparable on this write sample, while a second write is not separated (\S\ref{sec:sota}). $^\P$Mem0's API writer made 1{,}398 calls for the five conversations. $^\ddagger$LightMem's prompt quotes one test conversation, so its 1.7B cell uses the leak-free set (\sys{} scores 53.72 there); its 4B cell uses all 940 questions. $^\circ$EdgeMem's released code predates its paper, whose implementation is not public and which reports 61.01 with a GPT-4o-mini reader; the released code, run with its own evaluation script and reader, reproduces its repository's figure (69.9 against 69.1 on the non-adversarial questions). $^\star$SimpleMem also makes 6.6--7.0 LLM calls per question at retrieval, for planning and reflection, which the write-call column omits; its 1.7B writer loses 48 of 73 extraction windows under greedy decoding (8B: 3 of 73) and 39 of 73 at its released temperatures (0.1--0.3; one sampled run).

\paragraph{Notes on the other tables and figures.} \emph{Table~\ref{tab:realtalk}} is a controlled replay: every system gets one reference date, and both arms of a system use identical memories. \sys{}'s own answers are those of the first, replaced scoring (they already used the last session date), produced by its device harness with the same reader and sampler. The resolver's bracketed dates lengthen the prompt (at the median by 44--62 tokens here and by 22--77 on LoCoMo, depending on the system). $^\dagger$Of the three configurations written first, Mem0-8B and SeCom-8B used laptop Q4 writers and EdgeMem has no LLM writer; the eight written later used bf16 writers (Appendix~\ref{app:caveats}). $^\flat$Under the second judge the date gains of LightMem and SimpleMem are also not detected, Mem0-8B as released is comparable ($+1.9\ci{-1.8}{+5.5}$), and every other verdict is the same. \emph{Table~\ref{tab:deadline}}: the goodput difference, \sys{} minus Mem0, is $+2.3\ci{-1.5}{+6.1}$, and $+1.2\ci{-2.5}{+4.9}$ against Mem0 with dates; under the second judge $+3.6\ci{-0.2}{+7.5}$ and $+1.3\ci{-2.5}{+5.0}$. \emph{Table~\ref{tab:module}}: beyond the dates the reranker adds accuracy only for SeCom ($+9.0$). Elsewhere the + dates and + module columns differ by $-1.1$ to $+0.9$; that includes A-Mem and LightMem, where every candidate fits the budget and the reranker can change only the order, so differences of that size are run-to-run variation. With 100-token reasoning the gains are $+3.5$ to $+13.4$ and the verdicts are the same. Under the second judge the module helps six of the eight (not Mem0 with either writer) and the verdicts against \sys{} are the same. \emph{Table~\ref{tab:matched}}: with the 1.7B reader, cutting Mem0-8B or \core{} to shorter prompts than \sys{}'s does not lower their accuracy: Mem0-8B gains 2.0 points at a 900-token budget, and \core{} scores 51.7--52.5 at 600--1{,}300 tokens. Query-latency differences in Table~\ref{tab:sotareg} are therefore a budget effect. With the 4B reader, truncation costs \core{} 1.9--3.7 points (62.7, 62.3, 63.5 and 64.2 at 400, 600, 900 and 1{,}300 tokens, against 66.1). Truncation does lower the other baselines: A-Mem falls from 38.72 to 36.70 at 1,300 tokens with the 1.7B reader, and every baseline other than Mem0 falls at 400 tokens with the 4B reader (A-Mem $-9.5$, SeCom $-14.9$, MemoryOS $-8.3$, LightMem $-0.7$). \emph{Table~\ref{tab:category}} breaks the LoCoMo results of Table~\ref{tab:sotareg} down by question category. \emph{Table~\ref{tab:reasoning}}: Plain differs from Table~\ref{tab:sotareg} in the reader's quantization and runtime and, for the baselines, in the date line, which here is the last session date for every system. Without the adversarial questions the gains are $+4.1$ (\sys), $+3.4$ (\core{}) and $+0.4$ to $+2.9$ for the LLM-writer memories; this is descriptive, not a pre-specified rule.

\begin{figure*}[t]
\centering
\includegraphics[width=\textwidth]{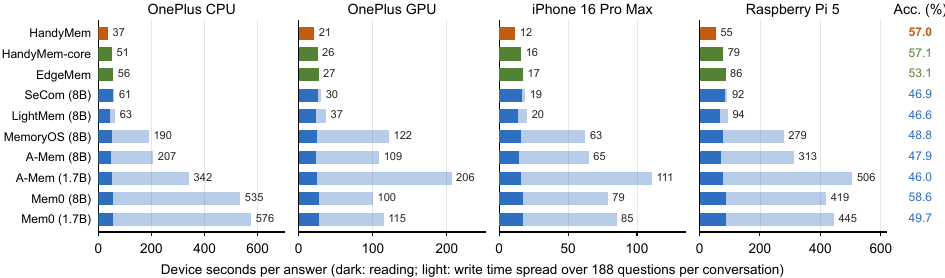}
\caption{Cost against accuracy on four devices, for each system's best arm (our dates and the 100-token reasoning budget; Tables~\ref{tab:reasoning} and~\ref{tab:dates}). Bars: modelled device seconds per answer (dark: reading; light: writing memory, spread over the 188 questions asked per conversation). Right: LoCoMo test accuracy. Times are modelled from measured rates and leave out retrieval; how each rate was set is in Appendix~\ref{app:tables} (``Frontier details'').}
\label{fig:frontier}
\end{figure*}

\paragraph{Frontier details.} In Figure~\ref{fig:frontiermain} every system is shown with our date resolver and up to 100 reasoning tokens. Figure~\ref{fig:frontier} shows reading and writing time separately on each device. Arms without dates or reasoning are less accurate (Tables~\ref{tab:dates} and~\ref{tab:reasoning}); without reasoning \sys{} scores 52.0 in 23\,s on the OnePlus CPU. On the OnePlus CPU the reader uses the sustained rates of a 94-question replay, and Mem0's writer uses the token rates measured by replaying all 292 of its recorded write calls for one conversation on that phone (median 328\,s per call). Every other writer, and Mem0's on the other devices, is costed at the 1.7B reader's uncached rates. That understates 8B writers, whose model is larger (on the OnePlus one session through Mem0's 8B writer took 3.8 times as long as through the 1.7B model; Appendix~\ref{app:write}), and overstates writers that a prompt cache helps (on the iPhone the cache cuts Mem0's measured replay from 4.3 to 1.0\,h). Fewer questions per conversation would raise every writer's cost per answer. On every device the only systems that no other beats on both accuracy and time are \sys{}, with reasoning (57.0) and without; \core{} with reasoning (57.1); and a single writer system, Mem0 with an 8B writer, our dates and reasoning (58.6). Reaching that last point costs 79--535 modelled device seconds per answer against 12--55 for \sys{} with reasoning (4.8 to 14.6 times; about 3 times on the iPhone if its measured cached replay is used), because the write calls of an average conversation (280), costed from their logged tokens, take a modelled 3.2 hours on the iPhone and 25.0 hours on the OnePlus CPU. Every other writer system is both less accurate and slower than \sys{}.

\paragraph{SeCom's retriever.} Our first SeCom rows searched its segments with bge-small (dense top 100) in place of its released retriever, and Tables~\ref{tab:loss}, \ref{tab:module}, \ref{tab:sotareg} and~\ref{tab:reasoning} and Figures~\ref{fig:frontiermain} and~\ref{fig:frontier} still use them (38.5 as released and 42.9 with dates in the laptop replay). Table~\ref{tab:realtalk}'s SeCom row uses bge-small too. In a rerun of the same segments with the released retriever (LLMLingua-2 compressed keys, the multi-qa-mpnet encoder), SeCom scores 39.9 and 44.7, the rows of Tables~\ref{tab:sota} and~\ref{tab:dates}. The two retrievers do not differ detectably ($+1.4\ci{-1.3}{+4.0}$ as released, $+1.8\ci{-1.1}{+4.7}$ with dates) although they share only 4.3 of their top 10 segments on average, and \sys{} stays superior under both judges. The rerun is a reconstruction from the saved ranked lists, not a run of SeCom's code: keys are recomputed and searched exactly, without FAISS, and the recomputed keys reproduce the saved bge-small top 10 for every question and the top 100 for 698 of 940.

\paragraph{Mem0-8B write sample and 4B reader.} A second, identically configured Mem0-8B write scores 52.66, a tie ($0.00\ci{-3.09}{+3.19}$) whose interval reaches below $-3$, so it is not separated: the comparable verdict depends on the write sample (at the 8B reader the two writes differ by 0.1 point). With the 4B reader, at the 25\% evidence budget fixed before the test run, \sys{} is 2.45 points behind Mem0-8B ($-2.45\ci{-5.96}{+1.06}$) and not comparable; at full evidence it ties in point estimate ($-0.11\ci{-3.40}{+3.19}$).

\paragraph{LongMemEval details.} On the 400 LongMemEval-S test questions \sys{} scores 54.50 against 44.00 for \core{} ($+10.50\ci{+6.00}{+15.00}$): here the rest of the read path matters. This is not a held-out test (Appendix~\ref{app:history}), and the lead has more than one source (the event-date calculator accounts for 14 of the 42 additional correct answers). On the 130 questions the writer baselines answered (margin 5), \sys{} is comparable to Mem0-8B ($+6.15\ci{-2.31}{+15.38}$) and superior to SeCom ($+26.92\ci{+17.69}{+36.15}$); Mem0-8B is better on knowledge-update questions (14 against 12 of 22, 64 against 55\%), the clearest cost of writing without an LLM, and on the 19 preference questions (47 against 26\%). With LongMemEval-M histories (median 476 sessions) for the same 400 test questions (pre-specified; a laptop llama.cpp run, where the S histories score 53.0 against 54.5 on the A100 above), \sys{} drops from 53.0 to 47.2 ($-5.8\ci{-10.2}{-1.5}$; second judge $-5.2$), beyond our 5-point margin: ten times the history competes for the same 2{,}300 tokens.

\paragraph{Loss analysis details.} For each of the 719 answerable LoCoMo test questions a judge (GPT-4o-mini) decides whether the reader's notes contain what the gold answer needs (for raw-turn systems a string match agrees within 1.5 points). \sys{} loses 14.3\% of answerable questions before the reader and 20.4\% at it; Mem0 with an 8B writer 14.9 and 22.8\%. The other writers lose 25--37\% before the reader (Table~\ref{tab:loss}; judged on the answers of Table~\ref{tab:reasoning}'s rerun). When the notes suffice, every system's reader answers 63--76\% of the questions, so the ordering of systems follows mostly what reaches the reader, through the write path and its retrieval.

\begin{table}[h]
\centering
\scriptsize
\setlength{\tabcolsep}{2.5pt}
\begin{tabular}{lrrrrr}
\toprule
System (writer) & Notes & Lost & Lost & Acc.\ when & Lost before, \\
 & suffice & before & at & sufficient & string match \\
\midrule
\sys{} & 83.9 & 14.3 & 20.4 & 75.6 & 15.8 \\
\core{} & 86.2 & 11.5 & 23.5 & 72.7 & 12.6 \\
Mem0 (8B) & 80.4 & 14.9 & 22.8 & 71.6 & -- \\
Mem0 (1.7B) & 69.4 & 24.6 & 25.2 & 63.7 & -- \\
LightMem (8B) & 63.1 & 29.9 & 23.5 & 62.8 & -- \\
MemoryOS (8B) & 64.8 & 30.7 & 21.7 & 66.5 & -- \\
SeCom (8B) & 65.2 & 31.7 & 22.5 & 65.5 & 34.9 \\
A-Mem (8B) & 57.4 & 36.6 & 20.7 & 63.9 & 35.2 \\
Plain RAG & -- & -- & -- & -- & 14.0 \\
EdgeMem & -- & -- & -- & -- & 23.1 \\
A-Mem (1.7B) & -- & -- & -- & -- & 38.2 \\
\bottomrule
\end{tabular}
\caption{Where answers are lost, in \% of the 719 answerable LoCoMo test questions (1.7B reader, no reasoning). Notes suffice: a judge (GPT-4o-mini) finds what the gold answer needs in the notes shown to the reader. Lost before: notes insufficient, answer wrong. Lost at: notes sufficient, answer wrong. Acc.\ when sufficient: accuracy where the notes suffice. Last column: ``lost before'' by a string match on the gold turns, for systems that show raw or lightly edited turns (714 questions with a gold turn).}
\label{tab:loss}
\end{table}

\begin{table*}[t]
\centering
\footnotesize
\setlength{\tabcolsep}{2.5pt}
\begin{tabular}{lrrrrrr}
\toprule
System (writer) & S & + dates & + module & Module gain [95\% CI] & \sys{} $-$ (S + dates) & \sys{} $-$ (S + module) \\
\midrule
Mem0 (1.7B) & 41.4 & 45.3 & 44.4 & $+3.0\ci{+0.7}{+5.1}$ & $+6.7\ci{+3.6}{+9.7}$ & $+7.7\ci{+4.6}{+10.7}$ \\
Mem0 (8B) & 50.6 & 53.7 & 53.7 & $+3.1\ci{+0.9}{+5.3}$ & $-1.7\ci{-4.6}{+1.2}$ & $-1.7\ci{-4.7}{+1.3}$ \\
A-Mem (1.7B) & 36.4 & 42.0 & 41.8 & $+5.4\ci{+3.1}{+7.7}$ & $+10.0\ci{+6.9}{+13.2}$ & $+10.2\ci{+7.1}{+13.3}$ \\
A-Mem (8B) & 38.2 & 44.6 & 43.5 & $+5.3\ci{+3.1}{+7.7}$ & $+7.4\ci{+4.3}{+10.6}$ & $+8.5\ci{+5.3}{+11.7}$ \\
SeCom (8B) & 38.5 & 42.9 & 51.9 & $+13.4\ci{+10.2}{+16.6}$ & $+9.1\ci{+6.1}{+12.2}$ & $+0.1\ci{-2.7}{+2.8}$ \\
LightMem (8B) & 39.6 & 43.2 & 44.1 & $+4.6\ci{+2.4}{+6.7}$ & $+8.8\ci{+5.6}{+12.0}$ & $+7.9\ci{+4.7}{+11.1}$ \\
MemoryOS (8B) & 41.8 & 44.9 & 44.4 & $+2.6\ci{+0.3}{+4.8}$ & $+7.1\ci{+3.8}{+10.5}$ & $+7.7\ci{+4.5}{+10.9}$ \\
EdgeMem 0.1.3 & 42.0 & 48.8 & 48.5 & $+6.5\ci{+3.6}{+9.4}$ & $+3.2\ci{+0.4}{+5.9}$ & $+3.5\ci{+1.0}{+6.1}$ \\
\bottomrule
\end{tabular}
\caption{What \sys{}'s parts add in front of other systems (LoCoMo test, 940 questions, Q8 reader, no reasoning, main judge; \sys{} scores 52.0 here). S: the system as released. + dates: with \sys{}'s date resolver. + module: with the resolver and the reranker over the system's own retrieved candidates, refilled to the same 2{,}300 tokens. Module gain: + module minus S. Last two columns: \sys{} minus the system. Findings: Appendix~\ref{app:tables} (``Notes on the other tables and figures'').}
\label{tab:module}
\end{table*}

\begin{table}[h]
\centering\small\setlength{\tabcolsep}{2.5pt}
\begin{tabular}{lrrrrrr}
\toprule
System & SH & MH & Tmp & OD & Adv & Non-Adv \\
\midrule
\sys{} & \textbf{79.0} & 46.8 & \textbf{60.0} & 25.5 & 10.0 & \textbf{65.8} \\
Mem0 (8B) & 77.2 & \textbf{54.8} & 40.0 & \textbf{29.8} & 11.8 & 62.2 \\
Mem0 (1.7B) & 69.8 & 52.4 & 12.9 & 21.3 & \textbf{12.7} & 51.3 \\
EdgeMem & 75.2 & 37.3 & 17.4 & 23.4 & 9.5 & 52.7 \\
\core{} & 75.2 & 51.6 & 63.2 & 23.4 & 10.9 & 65.1 \\
\bottomrule
\end{tabular}
\caption{LoCoMo test accuracy by question category at the 1.7B reader. SH: single-hop (391 questions); MH: multi-hop (126); Tmp: temporal (155); OD: open-domain (47); Adv: adversarial (221); Non-Adv: all non-adversarial (719). Bold: best among the published systems and \sys{}; \core{} is higher still on temporal questions (63.2).}
\label{tab:category}
\end{table}

\begin{table}[h]
\centering\small\setlength{\tabcolsep}{3pt}
\begin{tabular}{llrrr}
\toprule
Reader & System & Budget & Prompt tok & Acc \\
\midrule
1.7B & \sys{} & full & 1{,}459 & 52.66 \\
1.7B & Mem0 (8B) & 2{,}300 & 2{,}767 & 50.32 \\
1.7B & Mem0 (8B) & 1{,}300 & 1{,}730 & 51.28 \\
1.7B & Mem0 (8B) & 900 & 1{,}286 & 52.34 \\
1.7B & \core{} & 1{,}300 & 1{,}445 & 51.81 \\
1.7B & \core{} & 900 & 1{,}045 & 52.45 \\
\midrule
4B & \sys{} & 25\% & 540 & 63.51 \\
4B & \sys{} & 40\% & 740 & 65.32 \\
4B & Mem0 (8B) & 600 & 936 & 65.96 \\
4B & Mem0 (8B) & 400 & 691 & 66.06 \\
4B & \core{} & 900 & 1{,}045 & 63.51 \\
\bottomrule
\end{tabular}
\caption{Runs with the evidence cut to matched budgets (LoCoMo test). Budget: the evidence limit, in tokens or as a share of full evidence. Prompt tok: the resulting prompt length. Findings: Appendix~\ref{app:tables} (``Notes on the other tables and figures'').}
\label{tab:matched}
\end{table}

\begin{table*}[h]
\centering
\scriptsize
\setlength{\tabcolsep}{4pt}
\resizebox{\textwidth}{!}{\begin{tabular}{lrrlrrrr}
\toprule
 & \multicolumn{3}{c}{Reader Qwen3-1.7B} & Reader 4B & Write calls & \multicolumn{2}{c}{Measured s / answer} \\
\cmidrule(lr){2-4}\cmidrule(lr){7-8}
System (writer) & Acc & Non-Adv & $\Delta$ \sys{} $-$ system [95\% CI] & Acc & / conversation & OnePlus & Mac \\
\midrule
\sys{} & \textbf{52.66} & \textbf{65.8} & -- & 65.85 (63.51) & \textbf{0} & \textbf{21.0} & 1.30 \\
\midrule
Mem0 (1.7B) & 42.23 & 51.3 & $+10.43\ci{+7.23}{+13.72}$ superior & 53.40 & 280 & -- & 1.60 \\
Mem0 (4B) & 45.43 & 55.8 & $+7.23\ci{+3.83}{+10.53}$ superior & 60.53$^\S$ & 280 & -- & -- \\
Mem0 (8B) & 50.32 & 62.2 & $+2.34\ci{-0.74}{+5.43}$ comparable$^\flat$ & 65.96 & 280 & 43.6 & 1.62 \\
Mem0 (GPT-4o-mini)$^\P$ & 53.94 & 66.8 & $-1.28\ci{-4.36}{+1.70}$ reference & -- & 280 & -- & -- \\
A-Mem (1.7B) & 36.28 & 40.6 & $+16.38\ci{+13.09}{+19.79}$ superior & -- & 2{,}176 & -- & 1.52 \\
A-Mem (8B) & 38.72 & 43.9 & $+13.94\ci{+10.43}{+17.45}$ superior & 50.21 & 1{,}649 & -- & 1.35 \\
SeCom (8B) & 39.68 & 47.1 & $+12.98\ci{+9.68}{+16.28}$ superior & 52.77 & 26 & 38.8 & 1.49 \\
LightMem (8B)$^\ddagger$ & 39.26 & 46.0 & $+14.47\ci{+10.46}{+18.34}$ superior & 50.43 & 50 & -- & \textbf{1.20} \\
MemoryOS (8B) & 41.28 & 47.3 & $+11.38\ci{+7.87}{+14.79}$ superior & 54.04 & 1{,}034 & -- & 1.42 \\
SimpleMem (1.7B)$^\star$ & 25.21 & 15.6 & $+27.45\ci{+23.09}{+31.91}$ superior & -- & 35 & -- & -- \\
\quad at its released temperatures$^\star$ & 26.81 & 21.1 & $+25.85\ci{+21.49}{+30.00}$ superior & -- & 34 & -- & -- \\
SimpleMem (8B)$^\star$ & 40.74 & 48.1 & $+11.91\ci{+8.51}{+15.32}$ superior & 52.34 & 17 & -- & -- \\
EdgeMem 0.1.3$^\circ$ & 42.55 & 52.7 & $+10.11\ci{+6.91}{+13.19}$ superior & 53.72 & 0 & 42.1 & 1.55 \\
\midrule
\textit{\core{}} & 52.34 & 65.1 & $+0.32\ci{-2.13}{+2.87}$ & 66.06 & 0 & 37.6 & 1.41 \\
\textit{Plain RAG} & 44.79 & 54.5 & $+7.87\ci{+5.00}{+10.74}$ & -- & 0 & -- & 1.40 \\
\textit{Full context} & 43.30 & 54.1 & $+9.36\ci{+6.17}{+12.55}$ & -- & 0 & -- & -- \\
\bottomrule
\end{tabular}}
\caption{The pre-registered comparison, as it was run (LoCoMo test, 940 questions, 2{,}300 evidence tokens, adversarial questions included; A100 runs with a bf16 reader). Table~\ref{tab:sota} repeats the 1.7B comparison with one date line for all systems; the verdicts are the same. Non-Adv: accuracy on the 719 non-adversarial questions. $\Delta$: \sys{} minus the system; comparable if the interval's lower bound is above $-3$, superior if above 0. Reader 4B: \sys{} at full evidence and, in parentheses, at 25\% of it. Write calls: LLM calls to build one conversation's memory. Measured s/answer: median seconds per answer when each system's own prompt is replayed on the device; baselines are charged only for question embedding and search. Italic rows: references built from \sys{}'s code. $^\flat$A second write is not separated (\S\ref{sec:sota}). $^\P$Mem0 with its designed API writer, a reference without a verdict. $^\ddagger$Leak-free set at 1.7B. $^\circ$Released code, which predates the paper. $^\star$Further LLM calls at retrieval are not counted. $^\S$Read with its own 4B writer model. More on the columns and on the other marks is in Appendix~\ref{app:tables} (``Notes on Table~\ref{tab:sotareg}'').}
\label{tab:sotareg}
\end{table*}

\paragraph{GPT-4o-mini writers and GPU type.} A-Mem, SeCom and LightMem were written once with \texttt{gpt-4o-mini-2024-07-18} (temperature 0; 8{,}182, 128 and 192 write calls for the five conversations) and their ranked memories replayed through the shared reader; \sys{} stays superior to all three under both judges (by 12.3--16.9); against their 8B-writer rows they change by $-2.02\ci{-4.68}{+0.64}$, $+0.64\ci{-1.81}{+3.09}$ and $-2.44\ci{-6.02}{+1.15}$. Two of these replays ran on both an L4 and an A100 GPU with the same memories: accuracy differs by $0.00\ci{-0.64}{+0.64}$ (A-Mem) and $+0.21\ci{-0.53}{+0.96}$ (SeCom), with the same verdict on 99.1\% and 98.5\% of questions.

\begin{table}[t]
\centering\small
\resizebox{\linewidth}{!}{\begin{tabular}{@{}lrrr@{}}
\toprule
System & Plain & + reasoning & Gain \\
\midrule
\sys{} & 52.0 & \textbf{57.0} & $+5.0\ci{+2.8}{+7.3}$ \\
\core{} & 52.1 & 57.1 & $+5.0\ci{+2.6}{+7.4}$ \\
Mem0 (8B) & 50.6 & 53.6 & $+3.0\ci{+0.5}{+5.4}$ \\
EdgeMem & 42.0 & 46.9 & $+4.9\ci{+2.4}{+7.3}$ \\
Plain RAG & 45.5 & 49.1 & $+3.6\ci{+1.3}{+6.0}$ \\
MemoryOS (8B) & 41.8 & 45.1 & $+3.3\ci{+1.1}{+5.4}$ \\
Mem0 (1.7B) & 41.4 & 44.0 & $+2.7\ci{+0.2}{+5.1}$ \\
LightMem (8B) & 39.6 & 43.3 & $+3.7\ci{+1.4}{+6.0}$ \\
SeCom (8B) & 38.5 & 42.8 & $+4.3\ci{+2.1}{+6.4}$ \\
A-Mem (8B) & 38.2 & 41.0 & $+2.8\ci{+0.5}{+5.1}$ \\
A-Mem (1.7B) & 36.4 & 38.9 & $+2.6\ci{+0.4}{+4.7}$ \\
\bottomrule
\end{tabular}}
\caption{Each system's own LoCoMo test prompt (940 questions) answered by the Q8 1.7B reader. Plain: no reasoning tokens. + reasoning: at most 100 reasoning tokens. LightMem is scored on all 940 questions. Bold: best among the published systems and \sys{}. How Plain differs from Table~\ref{tab:sotareg}: Appendix~\ref{app:tables} (``Notes on the other tables and figures'').}
\label{tab:reasoning}
\end{table}

\paragraph{Two controls for the comparison.} With Mem0-8B at the best of its four pre-specified budgets (900 tokens), \sys{} is comparable to it ($+0.32\ci{-2.77}{+3.51}$) and stays superior to the other baselines. The second judge credits Mem0's native-prompt answers more (57.87; \sys{} $-$ Mem0 $-0.74\ci{-4.36}{+2.87}$).

\paragraph{Reader from another family.} With Llama 3.2 3B Instruct (Q4\_K\_M; prompts unchanged) the ordering of systems largely holds (rank correlation 0.83), \sys{} and \core{} tie ($+0.7\ci{-2.0}{+3.5}$), and \sys{} is superior to every published system, Mem0-8B with our dates included ($+5.2\ci{+2.0}{+8.4}$), which we do not read as a win: the prompts were written for Qwen and the writer systems' prompts are longer.

\paragraph{Fidelity of the replay (symmetric-prompt check).} With Mem0's own answer prompt at the 8B reader, Mem0 gains $+3.40\ci{+0.43}{+6.38}$, entirely on adversarial (unanswerable) questions ($+15.4$; $-0.28$ on the rest). Giving \sys{}'s evidence the same prompt keeps the two comparable at 8B ($+2.55\ci{-0.85}{+5.96}$) and \sys{} ahead at 1.7B ($+6.49\ci{+3.09}{+9.89}$); no prompt we tested shows the shared prompt understating Mem0 relative to \sys{}. With Mem0's prompt the reader often writes long answers; at 1.7B the 2{,}048-token cap truncated 158 Mem0 and 34 \sys{} answers, so the 1.7B difference partly reflects truncation.

Conversation-clustered 95\% CIs for the 1.7B verdicts of Table~\ref{tab:sotareg} (\sys{} $-$ system; five clusters, so unreliable in both directions): Mem0-8B $\ci{-0.60}{+4.14}$; Mem0-1.7B $\ci{+6.99}{+15.35}$; A-Mem-8B $\ci{+10.97}{+16.76}$; SeCom $\ci{+9.29}{+16.90}$; LightMem $\ci{+9.19}{+18.60}$; MemoryOS $\ci{+6.43}{+15.17}$; EdgeMem $\ci{+4.88}{+15.60}$; \core{} $\ci{-3.84}{+4.76}$. Under the second judge every verdict is unchanged; in the laptop replay of Table~\ref{tab:sota} \sys{} $-$ Mem0-8B is, under that judge, $+0.85\ci{-2.23}{+3.94}$. A second, identically configured Mem0-8B write changes Mem0's accuracy by $-0.11\ci{-2.55}{+2.34}$ at the 8B reader (by $+2.34$ at the shared 1.7B reader, \S\ref{sec:sota}) although its memories overlap the first write's by a Jaccard index of only 0.08.

\section{Reproducibility Details}
\label{app:repro}

The settings needed to rerun the experiments follow. This is a preprint of a paper under review. The supplementary material is an artifact of code and data in two archives, which we will release once the paper is accepted; where this paper cites the supplementary material for the deadline controller, it means the six-page \texttt{supplement.pdf} in the software archive. The software archive has the system's code, the baselines' integration code, configurations, question ids, the pre-registrations of the experiments behind the main tables (with their amendments, results and deviations), and scripts that regenerate Tables~\ref{tab:sota}, \ref{tab:dates}, \ref{tab:realtalk}, \ref{tab:deadline} and~\ref{tab:live}, the single-index live result and the accuracy and latency columns of Table~\ref{tab:devices} from the included files, without any API key; the archive's README lists what they do not cover (SeCom's released-retriever rows, whose judged answers are included without a scoring command, and the Mac's latency in Table~\ref{tab:devices}). The data archive has the reported answers, apart from the runs listed as left out below, with the main judge's verdict and, where the second judge ran (Appendix~\ref{app:write}), its verdict; run manifests; and the baselines' written memories, since two identically configured writes of one baseline can differ (Appendix~\ref{app:tables}). Left out for size and listed in the artifact's README: SeCom's full memory lists and a few other files above 50\,MB, the development runs behind the allocator's fitted curves, the Mac latency run and the devices' ingest logs, the run directories behind the Mem0 (4B) and GPT-4o-mini rows of Table~\ref{tab:sotareg} (their replays behind Table~\ref{tab:sota} are included), and our planning notes and chronological run log; the reranker-module column of Table~\ref{tab:module} has its outputs included but no regeneration script. Names of files and packages in the artifact were changed for anonymous review, so recorded code hashes no longer match the files. Rerunning from scratch needs the public benchmarks, a GPU for the writer baselines and judge API keys.

{\sloppy
\textbf{Data.} LoCoMo \citep{locomo}: 10 conversations split 5 dev / 5 test with seed 42 (test: conv-26, 30, 43, 47, 50; 940 questions, all five categories). LongMemEval-S \citep{longmemeval}: 100 dev and 400 test questions, all used for \sys{} and \core{}, 130 for the writer baselines (the 80 whose histories Mem0-8B and SeCom-8B had written, plus 50 others drawn by question type, seed 42). LongBench (360), InfiniteBench En.QA (351), BEAM (400 probe; 500K and 1M holdout, 1{,}400). REALTALK \citep{realtalk}: all 10 chats of its public release and all 728 of their questions (301 multi-hop, 319 temporal, 108 commonsense), none selected; 219 sessions and 8{,}944 turns, text only (image attachments are dropped, and a turn with no text becomes ``[image]''), session timestamps rewritten in LoCoMo's format; the conversion script is in the software archive. LongMemEval-M: the same 400 test questions over its longer histories. Question subsets: the 200 development questions of Table~\ref{tab:live} are 40 drawn at random from each development conversation (seed 20261108; 199 after the warm-up); the measured seconds per answer of Table~\ref{tab:sota} use 20 test questions per conversation on the OnePlus and 40 on the Mac, drawn with the same seed from the questions every 1.7B configuration answered; the Raspberry Pi's 100 are drawn from the 940 by conversation (seed 20261107). Question id lists are in the software archive.

\textbf{Models.} Qwen3-1.7B (revision 70d244c) and Qwen3-4B (1cfa9a7) (Hugging Face, non-thinking chat template, greedy, up to 2{,}048 new tokens: reached by two Table~\ref{tab:sotareg} answers and by A-Mem's (1.7B) keyword call on 14 questions, by 146 answer calls of the reasoning reruns and by 18 Llama 3.2 3B answers at its 512 cap; the 100-token reasoning arm turns thinking on, stops the trace at 100 tokens or at \texttt{</think>} (99.8\% reach 100), closes the tag and generates the answer in a second call with the prompt cache on); on devices Q8\_0 (1.7B) and Q4\_K\_M (4B) GGUF converted with llama.cpp 8642541b. bge-small-en-v1.5 (revision 5c38ec7) and bge-reranker-base (revision 2cfc18c), f16 and Q8\_0 GGUF on devices. Accuracy tables were computed with vLLM on A100 GPUs (L4 for the Mem0 GPT-4o-mini replay, \sys{}'s 4B full-evidence run and 270 LongMemEval-S questions); Tables~\ref{tab:sota}, \ref{tab:dates}, \ref{tab:realtalk} and~\ref{tab:reasoning} and the Llama rerun (Llama 3.2 3B Instruct, revision 006f5dc, Q4\_K\_M) used llama.cpp on the laptop; the on-device Q8\_0 runs reproduce the accuracy (Table~\ref{tab:devices}).

\textbf{\sys{} constants.} Units $\le$120 words; 30 candidates per retriever, RRF $k=60$; 10 entity candidates; rerank pool 60; margin 10 logits; keep 3--25 (40 for count, list or summary questions); event-date calculator on; 1 neighbour for the top 3; evidence budget 2{,}300; controller $L_{\text{fix}}=180$, $L_{\text{out}}=32$, $b_{\min}=96$, EMA 0.5 ($k=0.9$ for the one-knob comparator); allocator lines (fitted on all 2{,}257 development questions, which include the development questions of the device runs in \S\ref{sec:devices}) and $F$ in the supplementary material (\texttt{configs/allocator\_curves.json}, \texttt{configs/latency\_residuals.json}).

\textbf{Baselines.} LightMem here means \citet{lightmem}; a second system of that name \citep{zhang2026lightmem} drives tiered stores with small language models. Released code of Mem0 (\texttt{mem0ai} 2.2.1), A-Mem (commit f9a173d), SeCom (1738e56), LightMem (33c4d20), MemoryOS (587ed77), SimpleMem (db80b6a) and EdgeMem 0.1.3, vendored unchanged apart from the changes listed here, with bge-small in place of each default embedder (SeCom: its released encoder and retriever in Tables~\ref{tab:sota} and~\ref{tab:dates}, dense cosine top-100 bge-small search elsewhere; Appendix~\ref{app:tables}), LightMem's default rather than its LoCoMo extraction prompt, and Mem0's extraction prompt given the session date; Qwen3-1.7B/4B/8B writers (8B revision b968826) served by vLLM 0.32.0 in bf16, greedy, thinking off, at most 1{,}000 tokens (SimpleMem: 8{,}192, because its calls restate 40-turn windows, on an L4 GPU with the encoder on the CPU, and one run at its released temperatures on an RTX 5090; its retrieval-time planning and reflection calls use the writer model); GPT-4o-mini writers at temperature 0 (Mem0: 0.1, top-$p$ 0.1, 2{,}000 tokens); each system's own ranking; top-ranked memories filled into 2{,}300 evidence tokens (headers not counted) in rank order and laid out by session with dates, read by the shared prompt (Appendix~\ref{app:prompts}).

\textbf{What ran on which device.} Table~\ref{tab:coverage} lists the experiments behind the device claims. The devices are not tested equally, because they have different roles. The laptop is the accuracy reference and hosts the comparison with other systems; the OnePlus is the main test device; the iPhone checks the main results on a second phone; and the Raspberry Pi shows that the system also runs on a slower computer, on mains power.

\begin{table}[h]
\centering
\footnotesize
\setlength{\tabcolsep}{3pt}
\begin{tabular}{@{}lcccc@{}}
\toprule
Experiment & Mac & OnePlus & iPhone & Pi 5 \\
\midrule
LoCoMo test, full evidence & 940$^a$ & 940$^b$ & 940 & 940 \\
Answers under a deadline & \checkmark & \checkmark$^b$ & \checkmark & \checkmark \\
Time to store a turn & -- & \checkmark & \checkmark & \checkmark \\
Answering while storing & -- & \checkmark & \checkmark & -- \\
Replay of Mem0's writer & -- & \checkmark$^b$ & \checkmark & -- \\
Other writers on the device$^c$ & -- & \checkmark & -- & -- \\
One live index & -- & \checkmark & -- & -- \\
Battery energy & -- & \checkmark & -- & -- \\
Answer time of other systems & \checkmark & \checkmark & -- & -- \\
Accuracy of other systems$^d$ & \checkmark & -- & -- & -- \\
REALTALK, \sys{} & 728 & 728$^b$ & 728 & 728 \\
\bottomrule
\end{tabular}
\caption{Experiments per device (numbers: questions). $^a$Timed on 200 questions. $^b$On the CPU and the GPU. $^c$SeCom's 1.7B writer, Mem0's 8B writer and SimpleMem's 8B writer. $^d$Tables~\ref{tab:sota} and~\ref{tab:realtalk}; under one 10\,s deadline, Mem0's 8B-written memories were also read on the OnePlus.}
\label{tab:coverage}
\end{table}

\textbf{Devices.} Llama-server with \texttt{-c 8192 -np 1 --cache-ram 0} for the reader (writer-replay servers: \texttt{-c 10240}, prompt cache as stated per pass), 6 threads (OnePlus CPU), \texttt{-ngl 99} (Mac, iPhone, OnePlus OpenCL); Android in Termux; iOS through a host app around llama.cpp; Raspberry Pi OS Lite 64-bit, 4 threads, Active Cooler, mains power. The laptop runs llama.cpp build 11960 (commit 8642541b); the OnePlus runs the same commit, compiled from source in Termux (CPU and OpenCL builds), and the Pi's build script and the iOS host app name it too. Charge and thermal state logged per cell. For the iPhone row of Table~\ref{tab:devices}, the app embeds a Python 3.13 interpreter that runs the released pipeline unmodified and calls the three models on the phone itself; on 20 development questions its prompts and answers matched the laptop's exactly. A first attempt had matched none of the 20 prompts: a date library was missing from the app, which left dates unresolved without an error. The launcher gained a self-check, and a later attempt matched all 20, before any test question. The iPhone rows of Table~\ref{tab:live} and the iPhone's REALTALK run work the same way. The iPhone's other deadline runs (supplementary material) and its write replay are older and were not repeated: there the reader, embedder and reranker run on the phone, and only the non-model code (question rules, index lookups and prompt assembly; about 5\,ms per question) runs on a laptop and calls them over Wi-Fi, which adds latency and removes none. The OnePlus and the Raspberry Pi run the whole pipeline on the device in every run, and every energy claim and every claim about a competing LLM writer's effect on answers in time rests on the OnePlus. Charge state is held fixed across compared runs because phones throttle with battery level and charging: two full-evidence November runs on the iPhone that gave identical answers to all 940 questions, one starting unplugged and one held on the charger at 85\%, differed by 163 questions in how many were answered within 10\,s. Two comparisons do cross charge states and are disclosed where they appear: full evidence on battery against the deadline run on the charger, and the Q4 against the Q8 run. A \emph{warm-up} is the first question answered after a cell starts or resumes; the union of the warm-ups of the cells being compared is excluded (929--939 questions per comparison).

\textbf{Energy.} OnePlus, unplugged, screen on: battery charge-counter difference (1\,mAh resolution) times mean voltage per phase, net of the idle draw measured in the same run (0.26\,W in the per-turn run, 0.41\,W in the per-session run of Figure~\ref{fig:headline}, 1.06\,W in SeCom's pass and 0.37--0.66\,W in the 8B writer's); battery share against the full-charge counter read at the start of each run, at 3.9\,V nominal (7{,}795\,mAh, 109.4\,kJ, in the 1.7B writer's run; 109.8\,kJ in SeCom's; 8{,}001\,mAh, 112.3\,kJ, in the 8B writer's). The nine replayed write prompts are 8{,}630--8{,}894 tokens long (median 8{,}791; with the prompt cache a median of 848 are read again); each call runs at temperature 0 and may generate the recorded completion length plus 16 tokens (median 89 generated), and the output is discarded; per turn, phase energy over turns (0.38\,J) or over processing time only (0.20\,J).

\textbf{Logos in Figure~\ref{fig:overview}.} The Android robot is reproduced from work created and shared by Google and used according to terms described in the Creative Commons 3.0 Attribution License. The Apple and Raspberry Pi marks are trademarks of Apple Inc.\ and Raspberry Pi Ltd, drawn by us and used only to name the devices; no endorsement is implied.

\textbf{Statistics.} Paired question bootstrap, 10{,}000 resamples, seed 0 (controller cells: 2{,}000); latency replay order seed 20261108.

\textbf{Judges.} DeepSeek \texttt{deepseek-chat} (served as \texttt{deepseek-flash}; the provider pins no snapshot, and our verdicts date from November 3 to December 18, 2026; it drifted by 1.28 points on identical iPhone answers between November and December, Appendix~\ref{app:write}, but the comparisons hold when judged on one day, Appendix~\ref{app:caveats}, so a rerun should rescore with the pinned second judge), gpt-4o-mini-2024-07-18 as second judge; both at temperature 0 with a 32-token cap and up to three attempts per answer, with further passes for any answer left unjudged; the 221 unanswerable questions are scored against one fixed gold answer saying the conversation does not mention it; prompts in Appendix~\ref{app:prompts}.

}

\end{document}